\documentclass{article}
\usepackage[T1]{fontenc}
\usepackage{microtype}
\usepackage{graphicx}
\usepackage{booktabs}
\usepackage{hyperref}

\usepackage[preprint]{icml2027}
\usepackage{amsmath,amssymb,mathtools,amsthm}
\theoremstyle{plain}
\newtheorem{theorem}{Theorem}
\newtheorem{lemma}{Lemma}

\theoremstyle{definition}

\icmltitlerunning{Best Model Identification via Synchronous Elimination on Finite Benchmarks}
\begin{document}
\renewcommand{\today}{December 27, 2026}
\twocolumn[
  \icmltitle{When Can We Stop Evaluating a Large Language Model?\\
             Synchronous Elimination and Optimal Query Costs on Finite Benchmarks}
  \begin{icmlauthorlist}
    \icmlauthor{Zhikai Jia}{dut}
    \icmlauthor{Qiufen Xia}{dut}
  \end{icmlauthorlist}
  \icmlaffiliation{dut}{Dalian University of Technology}
  \icmlcorrespondingauthor{Qiufen Xia}{qiufenxia@dlut.edu.cn}
  \icmlkeywords{Best-arm identification, large language model evaluation, finite population inference, sequential testing, e-processes}
  \vskip 0.3in
]
\printAffiliationsAndNotice{}
\hypersetup{pdftitle={When Can We Stop Evaluating a Large Language Model? Synchronous Elimination and Optimal Query Costs on Finite Benchmarks},pdfauthor={Zhikai Jia and Qiufen Xia}}
\captionsetup{font=small,labelfont=bf,hypcap=false}
\setlength{\dbltextfloatsep}{12pt plus 2pt minus 2pt}
\setlength{\textfloatsep}{12pt plus 2pt minus 2pt}

\begin{abstract}
Evaluating large language models typically requires every model to answer every benchmark question. To select the best model, we can stop evaluating a candidate once we have enough evidence to rule it out. Existing methods exploit correlations by asking models the same questions. We observe that when strong models err on different questions, their average score can be more stable than any individual score. We propose \textsc{Refresh}, a synchronous elimination algorithm that compares each candidate with a weighted average of its rivals. We derive optimal weights from per-model query lower bounds for finite benchmarks. \textsc{Refresh} updates the weights periodically using observed paired score differences, without historical data. We prove that \textsc{Refresh} controls the probability of selecting a suboptimal model on every fixed score table and simultaneously attains all per-model lower bounds in our asymptotic regime. At the same error tolerance, our method outperforms all baselines in both average query cost across benchmarks and mean query cost on the worst benchmark.
\end{abstract}

\section{Introduction}
\label{sec:intro}
\begin{figure*}[t]
\centering
\includegraphics[width=0.965\textwidth]{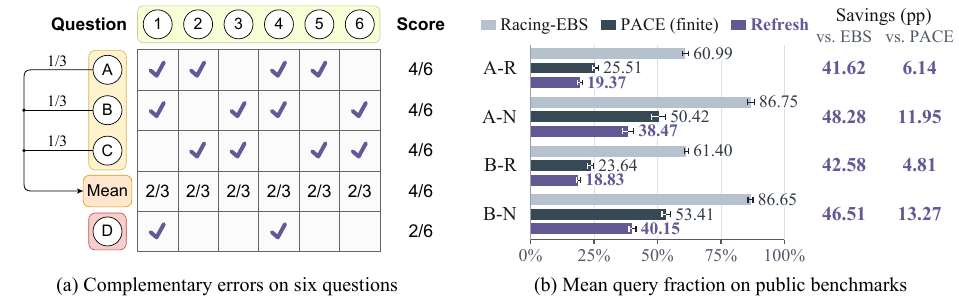}
\caption{\textbf{(a) Strong models can make complementary errors.} Models $A$, $B$, and $C$ each answer four questions correctly. Exactly two are correct on each question, so their average score is always $2/3$. \textbf{(b) Mean query fractions on public benchmarks ($\alpha=0.05$).} \textsc{Refresh} saves $41.62$--$48.28$ percentage points relative to \textsc{Racing-EBS} and $4.81$--$13.27$ relative to the finite-benchmark adaptation of \textsc{PACE}. A and B denote evaluation archives, R and N denote random and nearby groups, and error bars show $\pm 1$ cluster standard error. We compute differences from unrounded means.}
\label{fig:hero}
\end{figure*}

Evaluating $K$ large language models (LLMs) on $N$ questions takes $NK$ calls. How many questions must each model answer to identify the model with the highest mean with error probability at most~$\alpha$?

When two models tend to succeed or fail on the same questions, their score difference often varies less than either score alone. \textsc{SySRs} \citep{lyu2026} exploits this property by asking models the same questions and bounds the probability of error under a fixed budget. We ask how to minimize the number of calls for a given error guarantee.

Figure~\ref{fig:hero}a illustrates another way to save queries. Models $A$, $B$, and $C$ each answer four of six questions correctly, and no two miss the same question. Their average score is therefore exactly $2/3$ on every question. Let $\mu_{N,j}$ denote the full-benchmark mean of model $j$. If we establish that $(\mu_{N,A}+\mu_{N,B}+\mu_{N,C})/3>\mu_{N,D}$, then at least one rival must outperform $D$, so we can eliminate it.

This observation motivates \textbf{Refresh}, a synchronous elimination algorithm that compares a candidate's score on each question with a weighted average of its rivals' scores. \textsc{Refresh} estimates the weights after an initial sample and refits them whenever the number of questions doubles, using all paired score differences observed so far.

In Figure~\ref{fig:hero}a, equal weights remove all variation across questions. In general, which rivals should we use, and how much weight should each receive? If a rival is itself suboptimal, will it remain available for as long as we need it?

\paragraph{Main contributions.}
We derive optimal weights from a query lower bound for each model. If eliminating $i$ optimally requires a suboptimal rival $j$, we prove that $j$ has a strictly larger asymptotic lower bound on its query fraction. Thus $j$ remains available with high probability as $i$ approaches its bound.

\begin{itemize}
\setlength{\itemsep}{1pt}\setlength{\topsep}{2pt}\setlength{\parsep}{1pt}
\item We introduce \textbf{Refresh}, a synchronous elimination algorithm that adapts to correlations and complementary errors among models. It identifies the best model with a prescribed error guarantee without historical evaluation data (Section~\ref{sec:alg}).
\item We derive asymptotic query lower bounds for individual models on finite benchmarks, prove the \textbf{asymptotic optimality of Refresh}, and quantify the extra cost of using only pairwise comparisons (Sections~\mbox{\ref{sec:theory}--\ref{sec:pairwise}}).
\item Across four main settings in two public evaluation archives, \textbf{Refresh achieves the lowest mean query fraction in every setting} (Figure~\ref{fig:hero}b and Table~\ref{tab:archive}). Joint comparisons eliminate weak models earlier when strong models make complementary errors (Sections~\mbox{\ref{sec:synth}--\ref{sec:exp}}).
\end{itemize}

\subsection*{Related Work}

\paragraph{Efficient LLM evaluation.}
To estimate full-benchmark scores with fewer model calls, prior work selects representative subsets of questions \citep{maiapol2024,vivek2024} or uses historical evaluations to choose questions adaptively \citep{wu2026}. Model selection offers an additional way to reduce costs by stopping early on weaker candidates. \citet{zhou2025} and \citet{tolochinsky2026} combine bandit algorithms with low-rank matrix factorization to predict missing scores and accelerate selection. \textsc{Refresh} requires no historical data. It uses the candidates' scores on shared questions and exploits complementary errors among them.

\paragraph{Best model identification.}
Best-arm identification in multi-armed bandits is typically studied under a fixed budget \citep{audibert2010} or at fixed confidence \citep{garivier2016}. The correlated bandit method of \citet{gupta2021} requires known upper bounds on conditional expectations across arms. \citet{lyu2026} introduce \textsc{SySRs}, which exploits correlations by evaluating candidates on the same questions and bounds the error probability for a given budget. We study fixed-confidence identification and further exploit complementarity among multiple candidates to reduce query costs.

\paragraph{Sequential tests for finite populations.}
\textsc{Racing-EBS} \citep{bardenet2015,chen2016} eliminates candidates using empirical Bernstein--Serfling bounds for sampling without replacement. Our tests build on confidence sequences for sampling without replacement and betting supermartingales \citep{waudby2020,waudby2024,stark2023}. \textsc{PACE} \citep{kuang2026} compares multiple models via cone projections, assumes i.i.d.\ questions, and allows models skipped earlier to be queried again. We adapt it to synchronous elimination without replacement (Appendix~\ref{app:paceimpl}). We characterize the per-model query costs of irreversible elimination and the additional cost of pairwise comparisons.

\section{Problem Setup and Optimal Query Cost}
\label{sec:theory}

Let $X\in[0,1]^{N\times K}$ be a fixed score table. Its $r$th row $X_r$ records the scores of all $K$ models on question $r$, and $\mu_N=N^{-1}\sum_{r=1}^N X_r$ gives their mean scores on the full benchmark.

We draw a uniformly random permutation of the $N$ questions. All models start active. In each round, every active model answers the next question, at a cost of one query per answer. Once eliminated, a model can no longer be queried or selected. Evaluation stops as soon as one model remains. By the end of round $N$ at the latest, the algorithm selects one model $\hat{\imath}\in[K]$ and eliminates all remaining rivals.

The algorithm may use only observed scores and its own independent randomness. It cannot inspect question features in advance. For every fixed table $X$, we require
\begin{equation}
\label{eq:validity}
\mathbb{P}\left\{\mu_{N,\hat{\imath}} < \max_{1 \le j \le K} \mu_{N,j}\right\} \leq \alpha,
\end{equation}
where the probability is over the question order and the algorithm's randomness. Any model tied for the highest mean counts as correct. If model $i$ answers $T_i$ questions, evaluation takes $T=\max_i T_i$ rounds and costs $C=\sum_i T_i$ queries. Early elimination can reduce $C$ even when $T$ stays the same.

\paragraph{Query cost for closely matched models.}
To determine what fraction of the benchmark suffices to distinguish closely matched models, we let the mean gaps shrink as $N$ grows. Fix $K\geq2$, let $\ell=\log(1/\alpha_N)\to\infty$ with $\ell=o(N)$, and set the gap scale to $\delta=\sqrt{2\ell/N}$. Subtracting the mean across models on each question preserves all pairwise differences. This projection $P=I-\mathbf{1}\mathbf{1}^\top/K$ has range $H=\mathbf{1}^\perp$. We consider sequences in the local moderate deviation regime
\begin{equation}
\label{eq:local}
P\mu_N/\delta \to g, \qquad P\,\mathrm{Cov}_N(X)\,P \to V,
\end{equation}
where $\mathrm{Cov}_N(X)=N^{-1}\sum_{r=1}^N(X_r-\mu_N)(X_r-\mu_N)^\top$ is the finite population covariance. Assume that $g\in H$ has a unique largest component at index $b$ and that $V$ is positive definite on $H$. We write $V^{-1}$ for the inverse of $V$ on $H$, equivalently the restriction of the Moore--Penrose pseudoinverse to $H$.

For the pointwise asymptotic lower bounds in Theorems~\ref{thm:sharp} and~\ref{thm:pairwise}, we further assume that all rows belong to a fixed finite alphabet $\mathcal X\subset[0,1]^K$ independent of $N$. Binary scores, discrete rating scales, and metrics quantized to fixed precision all satisfy this assumption.

\paragraph{Two models.}
Suppose $(\mu_{N,1}-\mu_{N,2})/\delta\to\tau>0$ and the variance of paired score differences satisfies $\mathrm{Var}_N(X_{\cdot,1}-X_{\cdot,2})\to\sigma^2>0$. By Theorem~\ref{thm:sharp}, both models have the same optimal asymptotic query fraction
\[
f=\frac{\sigma^2}{\sigma^2+\tau^2}=\frac{1}{1+(\tau/\sigma)^2}.
\]
For fixed $\tau$, less variable paired differences mean fewer questions. The models need about half the benchmark when $\tau=\sigma$ and only a fifth when $\tau=2\sigma$.

\paragraph{Three or more models.}

What replaces $\tau/\sigma$ when $K\ge3$? We ask how far the relative means must shift for model $i$ to tie for first or win outright. All such vectors form a closed convex cone $\mathcal W_i=\{z\in H:z_i\ge z_j\ \forall j\}$. For each suboptimal model $i\ne b$, let $d_i$ be the distance from $g$ to this cone in the $V^{-1}$ metric and $f_i$ the corresponding query fraction,
\begin{equation}
\label{eq:proj}
d_i^2 = \min_{z \in \mathcal{W}_i} \|g - z\|_{V^{-1}}^2, \qquad f_i = \frac{1}{1 + d_i^2},
\end{equation}
and set $d_b=0$ for the best model. Whenever the algorithm correctly selects $b$, it must query $b$ as often as the last rival it eliminates. We therefore set $f_b=\max_{i\ne b}f_i$.

\begin{theorem}[Sharp query cost of synchronous elimination]
\label{thm:sharp}
\textbf{Lower bound.} Assume~\eqref{eq:local} and a fixed finite alphabet. For every sequence of synchronous policies satisfying~\eqref{eq:validity} and every $\epsilon>0$,
\[
\mathbb{P}\left\{\exists i \in [K] : T_i/N < f_i - \epsilon\right\} \to 0.
\]
\textbf{Achievability.} \textnormal{\textsc{Refresh}}, introduced in Section~\ref{sec:alg} (Algorithm~\ref{alg:refresh}), satisfies~\eqref{eq:validity} on every fixed table $X\in[0,1]^{N\times K}$. Under~\eqref{eq:local}, it achieves $T_i/N\xrightarrow{P}f_i$ and $\mathbb E[T_i/N]\to f_i$ simultaneously for all models. Thus the optimal asymptotic mean query fraction is
\begin{equation}
\label{eq:totalfrac}
\lim_{N \to \infty} \frac{\mathbb{E}[C]}{NK} = \frac{1}{K}\left(\sum_{i \neq b} f_i + \max_{i \neq b} f_i\right).
\end{equation}
\end{theorem}

In~\eqref{eq:totalfrac}, the sum accounts for all suboptimal models. The maximum accounts for querying the best model until its last rival exits. We first prove the lower bound and then derive the comparison weights from~\eqref{eq:proj}.

\subsection{Lower Bound on Query Cost}
\label{sec:lower}
\begingroup
\fontsize{9.5}{10.5}\selectfont
\setlength{\parskip}{2pt}
\setlength{\abovedisplayskip}{2.75355pt plus 1pt minus 2pt}
\setlength{\belowdisplayskip}{\abovedisplayskip}
\setlength{\abovedisplayshortskip}{\abovedisplayskip}
\setlength{\belowdisplayshortskip}{\belowdisplayskip}
Fix a suboptimal model $i\ne b$, choose $0<s<f_i$, and set $n=\lfloor sN\rfloor$. To show that $\mathbb P_X(T_i\le n)\to0$, consider the event
\[
E_n=\{T_i\le n,\ \hat{\imath}\ne i\}.
\]
Since elimination is irreversible, the complete scores on the first $n$ questions and the algorithm's random seed determine whether $E_n$ occurs. We fill in scores for eliminated models only for this analysis.

On any table $\widetilde X$ where $i$ is uniquely best,~\eqref{eq:validity} gives $\mathbb P_{\widetilde X}(E_n)\le\alpha_N$. We need a table whose first $n$ rows are hard to distinguish from those of the original table.

Since $s<f_i$, we have $s d_i^2/(1-s)<1$. We can therefore choose $z$ in the relative interior of $\mathcal W_i$ close enough to the projection that $s\|z-g\|_{V^{-1}}^2/(1-s)<1$. In Appendix~\ref{app:measure}, we construct $\widetilde X$ by adjusting the counts of distinct rows and show that under $X$, the log-likelihood ratio for the first $n$ complete rows satisfies
\begin{equation}
\label{eq:llr}
L_n=\ell\frac{s}{1-s}\|z - g\|_{V^{-1}}^2 + o_P(\ell).
\end{equation}
The likelihood under $X$ is in the numerator and that under $\widetilde X$ in the denominator. The factor $(1-s)^{-1}$ reflects sampling without replacement. As we observe more questions, the remaining questions leave less room for the tables to differ.

By~\eqref{eq:llr}, for some $\kappa>0$, the likelihood ratio is at most $e^{(1-\kappa)\ell}$ outside a set of prefixes of probability $o(1)$. Hence
\[
\mathbb P_X(E_n)\le e^{(1-\kappa)\ell}\alpha_N+o(1)\to0.
\]
On $X$, the probability of selecting the suboptimal model $i$ is at most $\alpha_N$, so $\mathbb P_X(T_i\le n)\to0$. Since $K$ is fixed, the bound holds simultaneously for all suboptimal models. With probability at least $1-\alpha_N$, the algorithm selects $b$, in which case $T_b=\max_{i\ne b}T_i$. Since $f_b=\max_{i\ne b}f_i$, for every $\epsilon>0$ we obtain
\[
\mathbb P_X\left\{\frac{T_i}{N}\geq f_i-\epsilon,\quad \forall i\in[K]\right\}\longrightarrow1.
\]
This proves the lower bound in Theorem~\ref{thm:sharp}.\qed

The bound applies to each model separately. Even with extra queries to other models, no synchronous elimination algorithm satisfying~\eqref{eq:validity} can reduce a model's query fraction below its bound by a fixed amount with nonvanishing probability.
\par\endgroup

\subsection{Optimal Weights and Supporting Rivals}
Equation~\eqref{eq:proj} also tells us which rivals to use in the comparison that eliminates model $i$ and how much weight to give each one.

Let $A_i$ have rows $(e_j-e_i)^\top$ for $j\ne i$. Then $A_iX_r$ gives each rival's score minus that of model $i$ on question $r$. Write $h_i=A_i g$ for the limiting scaled mean differences and $M_i=A_i V A_i^\top\succ0$ for the limiting covariance of the differences. Taking the Lagrange dual of half the squared distance in~\eqref{eq:proj} yields the unique optimizer
\begin{equation}
\label{eq:dual}
q_i = \arg\max_{q \geq 0}\left\{q^\top h_i - \frac{1}{2}q^\top M_i q\right\}.
\end{equation}
For each suboptimal model $i$, normalizing $q_i$ to sum to one gives the weights for the average in the introduction. We call rivals with positive weights the \textbf{supporting rivals} of $i$ and denote their set by
\[
\mathcal{S}_i = \mathrm{supp}(q_i) = \{j \neq i : q_{ij} > 0\}.
\]
Let $z_i$ be the projection of $g$ onto $\mathcal W_i$. The first-order conditions give $z_i=g-VA_i^\top q_i$. By complementary slackness, the optimal weights and the distance $d_i$ governing the query lower bound satisfy
\begin{equation}
\label{eq:compslack}
q_i^\top h_i = q_i^\top M_i q_i = d_i^2.
\end{equation}

If a supporting rival exits before $i$, the algorithm loses access to its scores on subsequent questions. The next lemma shows that each suboptimal supporting rival has a strictly higher query lower bound.
\begin{lemma}[Query lower bounds for supporting rivals]
\label{lem:support}
If $q_{ij} > 0$, then $d_j < d_i$. In particular, every suboptimal supporting rival $j \neq b$ satisfies $f_j > f_i$.
\end{lemma}

\begin{proof}
Since $q_{ij}>0$, complementary slackness gives $z_{i,j}=z_{i,i}=\max_k z_{i,k}$. Thus $z_i$ also belongs to $\mathcal W_j$, so $d_j\le d_i$.

If $d_j=d_i$, then $z_i$ also minimizes the distance from $g$ to $\mathcal W_j$. Strict convexity of the squared distance on $H$ implies that the two projections coincide. Their first-order conditions give
\[
A_i^\top q_i=V^{-1}(g-z_i)=A_j^\top q_j.
\]
The $j$th component is $q_{ij}>0$ on the left and $-\sum_{k\ne j}q_{jk}\le0$ on the right, a contradiction. Hence $d_j<d_i$.
\end{proof}

By Lemma~\ref{lem:support}, we can choose $f_i<s<1$ with $s<f_j$ for every suboptimal supporting rival $j$. By the lower bound in Section~\ref{sec:lower}, these rivals remain active through round $\lfloor sN\rfloor$ with high probability, and $b$ stays until the end with probability at least $1-\alpha_N$. Thus, as $i$ approaches its query lower bound, paired differences with all its supporting rivals remain available with high probability.

\paragraph{Which two models determine the number of rounds?}
Choose $i^\star\in\arg\min_{i\ne b}d_i$. If this model had a suboptimal supporting rival $j$, Lemma~\ref{lem:support} would give $d_j<d_{i^\star}$, contradicting the choice of $i^\star$. By~\eqref{eq:compslack} and $d_{i^\star}>0$, its support is nonempty, so $\mathcal S_{i^\star}=\{b\}$.

Let $\mathcal{H}_{ib}=\{z \in H : z_i \geq z_b\}$. Whenever a rival ties or beats $b$, some rival attains the global maximum. Thus $\bigcup_{i \neq b}\mathcal{W}_i = \bigcup_{i \neq b}\mathcal{H}_{ib}$. The formula for projection onto a half-space gives
\[
\begin{aligned}
\min_{i \neq b} d_i^2
&= \min_{i \neq b}\min_{z \in \mathcal{H}_{ib}} \|g-z\|_{V^{-1}}^2 \\
&= \min_{i \neq b} \frac{(g_b-g_i)^2}{(e_b-e_i)^\top V(e_b-e_i)}.
\end{aligned}
\]
Combining $f_b=\max_{i \neq b} f_i$ with~\eqref{eq:proj} yields
\[
f_b = \max_{i \neq b} \left(1 + \frac{(g_b - g_i)^2}{(e_b - e_i)^\top V (e_b - e_i)}\right)^{-1}.
\]
Thus the best model and the rival hardest to distinguish from it determine the optimal asymptotic number of rounds. Joint comparisons can reduce the total query cost by eliminating other models earlier. To do so, we need to estimate the weights in~\eqref{eq:dual} without knowing $g$ or $V$.

\section{The \textsc{Refresh} Algorithm}
\label{sec:alg}

\textsc{Refresh} estimates the comparison weights in~\eqref{eq:dual} from observed paired differences, refitting them after rounds $m,2m,4m,\ldots$. How can we adapt the weights while controlling the error probability?

\subsection{Sequential Testing on a Finite Benchmark}

Let $\mathcal F_t$ denote the history through round $t$, $A$ the active models, $r=N-t$ the number of remaining questions, and $S_j=\sum_{u=1}^{t}X_{u,j}$ the cumulative score of model $j\in A$. The next question is uniform among those remaining. Thus for $i,j\in A$, the next score difference $D_{ij}=X_{t+1,j}-X_{t+1,i}$ satisfies
\[
\mathbb E[D_{ij}\mid\mathcal F_t]
=\frac{N(\mu_{N,j}-\mu_{N,i})-(S_j-S_i)}{r}.
\]
Even if $i$ has the highest mean on the full benchmark, the next difference can have positive conditional mean. To remove the effect of past differences, we add back $(S_j-S_i)/r$. For nonnegative weights $v=(v_j)_{j\in A\setminus\{i\}}$ chosen before the draw, define
\begin{equation}
\label{eq:score}
Y_{ij} = D_{ij} + \frac{S_j - S_i}{r}, \quad L_i(v) = \sum_j v_j\left(1 - \frac{S_j - S_i}{r}\right),
\end{equation}
where, if $i$ is best, $\mathbb E[Y_{ij}\mid\mathcal F_t]=N(\mu_{N,j}-\mu_{N,i})/r\le0$. The weighted difference $\sum_j v_jY_{ij}$ then has nonpositive conditional mean and is bounded below by $-L_i(v)$. We maintain one or more betting accounts for each model. In each round we multiply each balance by the following factor, taking $0.99/0$ to mean $+\infty$.
\begin{equation}
\label{eq:factor}
1 + \min\left\{\frac{N}{r}, \; \frac{0.99}{[L_i(v)]_+}\right\}\sum_j v_j Y_{ij}.
\end{equation}
The factor in~\eqref{eq:factor} scales the corrected difference by $N/r$ while limiting the loss in a single round. Write $W_{t,i}$ for the total balance of model $i$. We can use the same threshold $1/\alpha$ for every model because an error requires eliminating any particular best model fixed in advance.

\begin{lemma}[Finite-sample error control]
\label{lem:valid}
Each model starts with capital $1$ split among accounts updated by~\eqref{eq:factor}. Before each draw, choose a cumulative score leader $j^\star\in\arg\max_{j\in A} S_j$. After the round, eliminate $i$ if $W_{t+1,i}\ge 1/\alpha$ or if the updated scores satisfy $S_{j^\star}^{\rm new}-S_i^{\rm new}>r-1$.

When only one model remains or the questions run out, return a remaining model with the highest cumulative score. If the round eliminates all models, return a model with the highest cumulative score among those active at the start of the round. This rule satisfies~\eqref{eq:validity} on every fixed table $X\in[0,1]^{N\times K}$.
\end{lemma}

\begin{proof}
Fix $i^\star\in\arg\max_j\mu_{N,j}$. For any active rival $j$, we have $S_j-S_{i^\star}\le r$ because the remaining $r$ questions can close a gap of at most $r$ points. Likewise, after this round, no rival can lead by more than $r-1$ points. Thus the cumulative score rule never eliminates $i^\star$.

By~\eqref{eq:score}, the weighted difference for $i^\star$ is at least $-L_{i^\star}(v)$ and has nonpositive conditional mean. The multiplier in~\eqref{eq:factor} is nonnegative and has conditional mean at most $1$. Freezing balances after elimination or stopping makes $W_{t,i^\star}$ a nonnegative supermartingale starting at $1$. Ville's inequality gives
\[
\mathbb P\{\exists t\le N: W_{t,i^\star}\ge1/\alpha\}\le\alpha.
\]
If $i^\star$ survives, the algorithm returns a best model whether it stops with one model or exhausts the benchmark. Thus the error probability is at most $\alpha$.
\end{proof}

\begin{algorithm}[!t]
\caption{Synchronous elimination with \textsc{Refresh}}
\label{alg:refresh}
\small\raggedright\begin{algorithmic}[1]
\STATE \textbf{Input} $N$ questions, $K$ models, error bound $\alpha$, and access to scores by question.
\STATE Set $\ell=\log(1/\alpha)$. Let $m=\min\{N,\lceil 0.10 N/\sqrt{1+\ell}\rceil\}$. Randomly permute the questions. Set $A=[K]$ and $S_j=0$.
\STATE For each model, split $90\%$ of its unit capital equally among seven leader accounts. Put $10\%$ in a joint comparison account with all weights initially zero.
\STATE \textbf{for} $t=0,1,\ldots,N-1$ \textbf{do}
\STATE \quad Set $r=N-t$ and choose $j^\star\in\arg\max_{j\in A}S_j$.
\STATE \quad If $t\in\{m,2m,4m,\ldots\}$, fit weights for each $i\in A$ by~\eqref{eq:fit} using paired differences from the first $t$ rounds. Keep all balances.
\STATE \quad Query all models in $A$ on the next question. Denote the updated cumulative scores by $S^{\rm new}$.
\STATE \quad Mark models with $S_{j^\star}^{\rm new}-S_i^{\rm new}>r-1$ for elimination. For the rest, update accounts by~\eqref{eq:factor} using this round's scores and the old $S$. Mark models with $W_{t+1,i}\ge1/\alpha$.
\STATE \quad Set $S\leftarrow S^{\rm new}$. If all models are marked, return a model in $A$ with the highest cumulative score.
\STATE \quad Remove marked models from $A$ and zero their weights. If $|A|=1$, return the sole remaining model.
\STATE \textbf{Return} a model in $A$ with the highest cumulative score.
\end{algorithmic}
\end{algorithm}

\subsection{Estimating the Optimal Comparison Weights}
The objective in~\eqref{eq:dual} depends on the mean and covariance of the score differences. We can estimate both from paired scores. To fit weights for model $i$ after round $t$, form the $t\times(|A|-1)$ matrix $D$ whose row $u$ gives the score of each rival $j\in A\setminus\{i\}$ minus that of $i$ on question $u$. With a vector of ones as the response, we solve the nonnegative ridge regression problem
\begin{equation}
\label{eq:fit}
\hat{v}_i = \arg\min_{v \geq 0} \left\{ \|Dv - \mathbf{1}\|^2 + 8\|v\|^2 \right\}.
\end{equation}
Why use a vector of ones? Expanding the square and dropping constants turns~\eqref{eq:fit} into the equivalent problem of maximizing
\[
v^\top D^\top\mathbf{1}-\tfrac12 v^\top(D^\top D+8I)v.
\]
Set $v=\delta q$ and divide the objective by $t\delta^2$. At the first fit, the linear coefficient converges to $h_i$ and the matrix in the quadratic term to $M_i$, yielding precisely the objective in~\eqref{eq:dual} (Appendix~\ref{app:attain}). Thus $\hat v_i/\delta\xrightarrow{P}q_i$. The algorithm uses $\hat v_i$ directly and needs no knowledge of $g$ or $V$.

\subsection{Capital Allocation and Weight Updates}
To compare each model with the leader before the first fit, Algorithm~\ref{alg:refresh} splits $90\%$ of the initial capital equally among seven accounts. Each assigns weight only to the leader $j^\star$ chosen before the draw. The seven weights are $0.01,0.025,0.05,0.1,0.2,0.4,0.8$, respectively. These accounts keep their balances unchanged when $i=j^\star$ or $S_{j^\star}-S_i\ge r$.

The remaining $10\%$ funds the joint comparison account. Its balance stays fixed for the first $m$ rounds and then updates using the latest estimate $\hat v_i$. When a rival exits, \textsc{Refresh} sets its weight to zero and keeps the others. Each time the number of questions answered doubles, the algorithm refits the weights while balances continue to accumulate.

In Algorithm~\ref{alg:refresh}, $m=o(N)$ makes the initial phase a vanishing fraction of the benchmark, while $m\delta^2\to\infty$ makes the estimation error negligible relative to the gap scale. The ridge penalty stabilizes the fit in small samples and has coefficient $O(1/t)$ after normalization. We solve~\eqref{eq:fit} by nonnegative coordinate descent (Appendix~\ref{app:attain}).

\subsection{Asymptotic Optimality of \textsc{Refresh}}
Under~\eqref{eq:local}, all models complete the first $m$ rounds with probability tending to $1$. Appendix~\ref{app:attain} shows that $\hat v_i/\delta\xrightarrow{P}q_i$ at the first fit and that this convergence holds uniformly over subsequent fits as long as the supporting rivals remain active.

Fix a suboptimal model $i$ and choose $f_i<s<1$ with $s<f_j$ for every suboptimal supporting rival $j$. Let $n=\lfloor sN\rfloor$. Outside an event of vanishing probability, if $i$ remains active through round $n$, all its supporting rivals have been available throughout. The log growth of the joint comparison account relative to its initial balance is then
\begin{equation}
\label{eq:loggrow}
\begin{aligned}
&N\delta^2\Bigl(q_i^\top h_i - \tfrac{1}{2}q_i^\top M_i q_i\Bigr)\!\int_0^s \frac{du}{(1-u)^2} + o_P(\ell) \\
&\qquad = \ell d_i^2\frac{s}{1-s} + o_P(\ell).
\end{aligned}
\end{equation}
Since $s>f_i$, we have $d_i^2s/(1-s)>1$. Thus, except on an event of vanishing probability, the log growth exceeds $\ell+\log 10$. Starting at $0.1$, the joint comparison account alone has then reached $1/\alpha_N$, contradicting the survival of $i$. Hence $\mathbb P(T_i>n)\to0$.

Letting $s\downarrow f_i$ and applying the lower bound in Section~\ref{sec:lower} gives $T_i/N\xrightarrow{P}f_i$. Appendix~\ref{app:attain} extends this convergence to arbitrary bounded score tables satisfying~\eqref{eq:local} by directly bounding the probability of early elimination under \textsc{Refresh}. On correct selection, $T_b=\max_{i\ne b}T_i$, so the best model also attains $f_b$. Since $K$ is fixed and $0\le T_i/N\le1$, convergence holds simultaneously and $\mathbb E[T_i/N]\to f_i$. This proves Theorem~\ref{thm:sharp}.

\paragraph{Two closely matched leaders.}
Suppose the top two models have mean gap $(\tau+o(1))\delta$, the variance of their paired differences tends to $\sigma^2>0$, and all other models trail by gaps bounded away from zero. The two-stage policy in Appendix~\ref{app:twofinal} eliminates those other models in $o_P(N)$ rounds and achieves an asymptotic mean query fraction of
\begin{equation}
\label{eq:twofinal}
\frac{2}{K}\frac{\sigma^2}{\sigma^2 + \tau^2}.
\end{equation}

\section{How Many Queries Do Joint Comparisons Save?}
\label{sec:pairwise}

\textsc{Refresh} lets several rivals contribute evidence for eliminating model $i$. How many extra queries are needed if early elimination requires finding a single rival that significantly outperforms $i$?

Consider policies that can eliminate $i$ before the final decision only when a pairwise test against an active rival $j\ne i$ rejects. We call such a rejection a pairwise certificate and denote its time by $\tau_{ij}$. For every table $X$ with $\mu_{N,i}\ge\mu_{N,j}$, we require $\mathbb P_X(\tau_{ij}\le N)\le\alpha_N$. Write $\sigma_{ij}^2=(e_j-e_i)^\top V(e_j-e_i)$. For $i\ne b$, we use the higher-scoring rival easiest to distinguish from $i$ to define
\[
c_i = \max_{j \neq i} \frac{g_j - g_i}{\sigma_{ij}}, \qquad p_i = \frac{1}{1 + c_i^2}, \qquad p_b = \max_{i \neq b} p_i.
\]

\begin{theorem}[Optimal query fractions for pairwise comparisons]
\label{thm:pairwise}
Assume~\eqref{eq:local} and a fixed finite alphabet. For every sequence of policies satisfying~\eqref{eq:validity} and restricted to pairwise certificates, and for every $\epsilon>0$,
\[
\mathbb P\{\exists i\in[K]:T_i/N<p_i-\epsilon\}\to0.
\]
Running the test in~\eqref{eq:factor} at level $\alpha_N/(K-1)$ for each ordered pair of models attains all $p_i$ simultaneously. Moreover, $p_b=f_b$ and $p_i\ge f_i$ for every suboptimal model. If the optimal joint comparison strictly outperforms every comparison with a single rival, then $p_i>f_i$.
\end{theorem}

Appendix~\ref{app:pairs} gives the full proof. To rank first, $i$ must match or beat every rival simultaneously. Matching any one higher-scoring rival requires at most as large a shift in the means, so $c_i\le d_i$.

By Theorem~\ref{thm:pairwise}, both approaches have the same optimal asymptotic number of rounds. Restricting the policy to pairwise comparisons increases the optimal asymptotic mean query fraction by
\[
\frac{1}{K}\sum_{i\ne b}(p_i-f_i).
\]

All extra queries go to suboptimal models. On binary score tables, $p_i>f_i$ if and only if $q_{ij}>0$ for some suboptimal rival $j\ne b$ (Appendix~\ref{app:binary}).

This yields a testable prediction. When model $i$ has multiple supporting rivals, joint comparisons should eliminate it earlier, even if the total number of rounds stays the same. We test this prediction next on examples with known $p_i$ and $f_i$.

\begin{figure*}[t]
\centering
\includegraphics[width=0.97\linewidth]{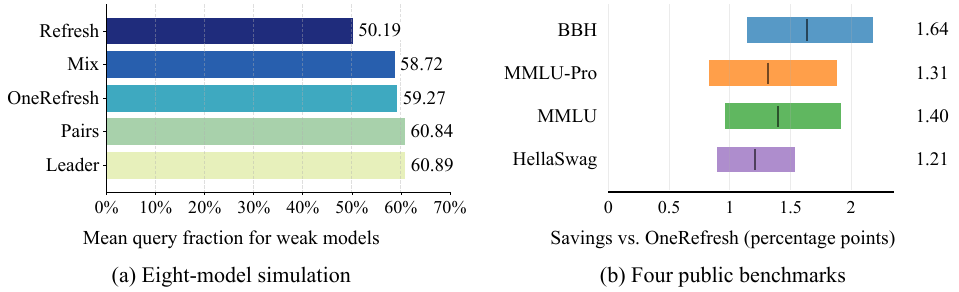}
\caption{\textbf{(a) Eight-model simulation.} Mean query fraction for the four weak models over 32 permutations, with $N=262{,}144$ and $\ell=128$. \textbf{(b) Complementary groups on public benchmarks.} For one group per benchmark, we report the reduction in the mean query fraction for the eight weak models when switching from \textsc{OneRefresh} to \textsc{Refresh}, in percentage points. Vertical marks denote means. Colored intervals give $95\%$ confidence intervals from paired resampling of 64 question permutations at $\alpha=0.01$.}
\label{fig:empirical}
\end{figure*}

\section{When Do Joint Comparisons Help?}
\label{sec:synth}

Theorem~\ref{thm:pairwise} predicts that several strong rivals can jointly eliminate a weak model earlier. We test this prediction on synthetic score tables with known query limits and then look for the same pattern in public evaluations.

\paragraph{Comparisons.}
To measure the effect of refitting, we disable all fits after round $m$ in \textsc{Refresh}. This single-fit variant, \textsc{Mix}, retains the error guarantee and asymptotic query fractions of Theorem~\ref{thm:sharp} (Appendix~\ref{app:attain}). \textsc{Leader} splits all initial capital equally among the seven leader accounts.

To isolate the effect of joint comparisons, \textsc{OneRefresh} refits on the same schedule as \textsc{Refresh} but uses only the current leader as a rival. \textsc{Pairs} fits a separate weight for each ordered pair of models and eliminates a candidate as soon as any rival provides sufficient evidence. All methods use the same question order.

\paragraph{Four models.}
To eliminate model~4 as early as possible, does it suffice to compare it with the best model, model~1? We fix $V=P/4$ and express the mean gaps from model~1 in units of $\delta$.

\begin{table}[t]
\centering
\caption{Query fraction for model~4 (\%, lower is better). Each setting has four models, of which three or one are strong. We report means $\pm$ standard errors over 32 permutations.}
\label{tab:curve}
\footnotesize
\renewcommand{\arraystretch}{1.08}
\setlength{\tabcolsep}{2pt}
\begin{tabular*}{\linewidth}{@{\extracolsep{\fill}}rrlcc@{}}
\toprule
$N$ & $\ell$ & Method & 3 strong & 1 strong \\
\midrule
 &  & \textsc{Leader} & $ 62.08 \pm 2.33 $ & $ 72.61 \pm 2.00 $ \\
4,096 & 8 & \textsc{Mix} & $ 61.52 \pm 2.31 $ & $ 72.73 \pm 1.98 $ \\
 &  & \textsc{Refresh} & $ 61.05 \pm 2.26 $ & $ 72.61 \pm 2.02 $ \\
\midrule
 &  & \textsc{Leader} & $ 61.47 \pm 1.14 $ & $ 72.38 \pm 0.93 $ \\
32,768 & 32 & \textsc{Mix} & $ 61.21 \pm 1.17 $ & $ 72.36 \pm 0.93 $ \\
 &  & \textsc{Refresh} & $ 60.72 \pm 1.14 $ & $ 72.26 \pm 0.92 $ \\
\midrule
 &  & \textsc{Leader} & $ 61.02 \pm 0.43 $ & $ 71.95 \pm 0.42 $ \\
262,144 & 128 & \textsc{Mix} & $ 60.31 \pm 0.50 $ & $ 71.95 \pm 0.42 $ \\
 &  & \textsc{Refresh} & $ 57.55 \pm 0.44 $ & $ 71.93 \pm 0.42 $ \\
\midrule
\multicolumn{3}{@{}l}{Pairwise limit $p_4$} & $58.14$ & $71.17$ \\
\multicolumn{3}{@{}l}{Joint limit $f_4$} & $\mathbf{55.60}$ & $71.17$ \\
\bottomrule\end{tabular*}
\end{table}

\emph{Three strong models and one weak model.}
With gaps $(0,0.16,0.16,0.60)$, models~2 and~3 trail model~1 slightly but outperform model~4 by a wide margin. Combining the top three with optimal weights slightly reduces their mean advantage over model~4. The standard deviation of the paired differences falls proportionally more, so the signal-to-noise ratio increases. By Theorem~\ref{thm:pairwise}, joint comparisons lower the optimal asymptotic query fraction for model~4 from $58.14\%$ to $55.60\%$ (Figure~\ref{fig:limits}).

\emph{One strong model and three weak models.}
With gaps $(0,0.45,0.45,0.45)$, models~2 and~3 tie model~4. The optimal joint comparison puts all weight on model~1. Both approaches have the same asymptotic limit of $71.17\%$.

As $N$ and $\ell$ grow, the query fraction of \textsc{Refresh} approaches the joint limit in both settings (Table~\ref{tab:curve}). The gain is largest with three strong models. At the largest $N$, \textsc{Refresh} queries model~4 on $57.55\%$ of the questions, saving $3.47$ percentage points over \textsc{Leader} and $2.76$ over \textsc{Mix}. With only one strong model, the three methods differ by at most $0.02$ percentage points.

\begin{table*}[t]
\centering
\caption{Mean query fractions on two public evaluation archives (\%, mean $\pm$ standard error clustered by model group). Each group contains 12 models and $\alpha=0.05$. R and N denote random and nearby groups. The last column counts the score tables, out of 464, on which \textsc{Refresh} uses fewer queries, the same number, or more queries than the listed method. Counts use means over 32 permutations per table.}
\label{tab:archive}
\small\setlength{\tabcolsep}{1pt}\renewcommand{\arraystretch}{1.16}
\medmuskip=3mu
\newcommand{\querycounts}[3]{\makebox[2em]{#1}/\makebox[2em]{#2}/\makebox[2em]{#3}}
\begin{tabular*}{\linewidth}{@{\extracolsep{\fill}}lccccc@{}}
\toprule
Method & \textsf{A-R} & \textsf{A-N} & \textsf{B-R} & \textsf{B-N} & Fewer / Same / More \\
\midrule
\multicolumn{6}{@{}l}{\emph{Existing tests adapted to synchronous evaluation}} \\
\textsc{Racing-EBS} \citep{chen2016} & $60.99 \pm 1.26$ & $86.75 \pm 1.38$ & $61.40 \pm 0.78$ & $86.65 \pm 0.95$ & \querycounts{464}{0}{0} \\
\textsc{PPR} \citep{waudby2020} & $44.52 \pm 1.32$ & $71.33 \pm 2.20$ & $50.49 \pm 1.09$ & $78.38 \pm 1.32$ & \querycounts{464}{0}{0} \\
\textsc{Paired} (doubling schedule) & $29.24 \pm 1.16$ & $52.93 \pm 2.32$ & $27.97 \pm 0.98$ & $54.97 \pm 1.44$ & \querycounts{464}{0}{0} \\
\textsc{PACE} (finite) \citep{kuang2026} & $25.51 \pm 1.23$ & $50.42 \pm 2.68$ & $23.64 \pm 1.10$ & $53.41 \pm 1.67$ & \querycounts{406}{0}{58} \\
\textsc{Alpha} leader \citep{stark2023} & $22.81 \pm 1.03$ & $44.25 \pm 2.58$ & $26.26 \pm 0.98$ & $52.89 \pm 1.58$ & \querycounts{464}{0}{0} \\
\midrule
\multicolumn{6}{@{}l}{\textsc{Refresh} \emph{and ablations}} \\
\textsc{IID-Refresh} (no correction) & $26.17 \pm 1.25$ & $51.33 \pm 2.70$ & $24.61 \pm 1.12$ & $54.49 \pm 1.66$ & \querycounts{463}{1}{0} \\
\textsc{OneRefresh} (leader only) & $19.43 \pm 0.93$ & $38.57 \pm 2.15$ & $18.93 \pm 0.82$ & $40.38 \pm 1.38$ & \querycounts{307}{54}{103} \\
\textsc{Mix} (single fit) & $19.56 \pm 0.93$ & $38.73 \pm 2.16$ & $18.99 \pm 0.82$ & $40.55 \pm 1.38$ & \querycounts{398}{30}{36} \\
\textbf{\textsc{Refresh} (ours)} & $\mathbf{19.37 \pm 0.92}$ & $\mathbf{38.47 \pm 2.14}$ & $\mathbf{18.83 \pm 0.81}$ & $\mathbf{40.15 \pm 1.36}$ & --- \\
\midrule
Replays & 3,072 & 2,560 & 5,120 & 4,096 & --- \\
\bottomrule
\end{tabular*}
\end{table*}

\paragraph{Eight models.}
How much can early elimination save when identifying the best model still takes almost every question?

\emph{Four strong and four weak models.}
The best model leads the other three strong models by just $0.02\delta$ and the four weak models by $0.60\delta$. Theorem~\ref{thm:pairwise} predicts about $0.9992N$ rounds for both methods at the asymptotic optimum. Joint comparisons lower each weak model's limiting query fraction from $58.14\%$ to $47.70\%$.

\emph{Results.}
For $N=262{,}144$ and $\ell=128$, \textsc{Refresh} queries weak models on $50.19\%$ of questions on average. This saves $10.66$, $9.08$, and $8.54$ percentage points over \textsc{Pairs}, \textsc{OneRefresh}, and \textsc{Mix}, respectively (Figure~\ref{fig:empirical}a, using unrounded means).

All methods query strong models on about $99.94\%$ of questions. Overall, \textsc{Refresh} cuts the query fraction from $80.39\%$ for \textsc{Pairs} to $75.06\%$ (Table~\ref{tab:eight}). Early exits by weak models account for almost all of the roughly $111{,}700$ calls saved per run.

\paragraph{Complementary groups on public benchmarks.}
Can weak models exit earlier when strong models score similarly but miss different questions?

\emph{Four strong and eight weak models.}
We construct candidate groups on \textsf{BBH}, \textsf{MMLU-Pro}, \textsf{MMLU}, and \textsf{HellaSwag}. The four strong models in each group score within $0.8$ percentage points of one another. The eight weak models trail the best by $2.5$--$4.5$ percentage points.

We select complementary groups using the full score tables. For each weak model, we measure the relative gain in the signal-to-noise ratio of paired differences when we replace the best single rival's score by the average of the four strong models on each question. On each benchmark, we keep the group with the largest mean gain across its eight weak models (Appendix~\ref{app:multireal}).

\emph{Results.}
At $\alpha=0.01$, all methods share 64 question permutations. \textsc{Refresh} achieves the lowest mean query fraction for weak models in all four groups (Table~\ref{tab:realfront}).

\textsc{OneRefresh} and \textsc{Refresh} update weights at the same rounds. The former uses only the current leader, whereas the latter can combine several rivals. On \textsf{BBH}, joint comparisons reduce the mean query fraction for the eight weak models from $37.96\%$ to $36.32\%$. Savings range from $1.21$ to $1.64$ percentage points across the four groups, with all four paired $95\%$ confidence intervals above zero (Figure~\ref{fig:empirical}b).

Across all twelve models, \textsc{Refresh} still saves $0.80$--$1.09$ percentage points over \textsc{OneRefresh} (Table~\ref{tab:realfront}). With the actual benchmark sizes, this amounts to about $753$ to $1{,}571$ fewer calls per run.

How much does \textsc{Refresh} save when we select models without screening for complementary errors?

\section{Experiments on Public LLM Benchmarks}
\label{sec:exp}

Without screening for complementary errors, \textbf{\textsc{Refresh} still achieves the lowest mean query fraction in all four main settings} (Table~\ref{tab:archive}). Across $14{,}848$ replays, it queries about $2{,}560$ fewer entries per run than the finite-benchmark adaptation of \textsc{PACE}.

\paragraph{Random and nearby groups.}
The main experiments span $11$ benchmarks in two public evaluation archives. We select $192$ models from archive~A \citep{wu2026} whose publishers are absent from the historical set and $384$ models from archive~B \citep{maiapol2024}. Each group has $12$ candidates.

We randomly permute the models and split them into successive groups of $12$ (\textsf{A-R}, \textsf{B-R}). To simulate selection among closely matched models, we also form nearby groups (\textsf{A-N}, \textsf{B-N}) by sorting models by their scores on \textsf{MMLU-Pro} and \textsf{MMLU}, respectively, and grouping consecutive models. We exclude the benchmark used for grouping from the corresponding evaluation (Appendix~\ref{app:protocol}).

\paragraph{Evaluation protocol.}
One query reveals one model's score on one question. We set $\alpha=0.05$ and use the same $32$ question permutations for all methods on each table. We adapt existing methods to the same synchronous protocol without replacement (Appendix~\ref{app:paceimpl}) and compare mean query fractions $C/(NK)$ and empirical error rates.

\paragraph{Comparison with existing methods.}
On average, \textsc{Refresh} queries just $19.37\%$ and $18.83\%$ of the full table in the two random settings, and $38.47\%$ and $40.15\%$ in the nearby settings (Figure~\ref{fig:hero}b).

\par\smallskip\noindent Among the five external baselines, \textsc{Alpha} leader has the lowest query fraction on \textsf{A-R}, \textsf{A-N}, and \textsf{B-N}. Finite \textsc{PACE} leads on \textsf{B-R}. \textsc{Refresh} saves $3.44$--$12.75$ percentage points over the best external baseline in each setting (Table~\ref{tab:alphaci}).

\begin{table}[t]
\centering
\caption{Reduction in query fraction with \textsc{Refresh} relative to two baselines (percentage points). Brackets give $95\%$ confidence intervals from paired resampling of model groups.}
\label{tab:alphaci}
\footnotesize\setlength{\tabcolsep}{1pt}\renewcommand{\arraystretch}{1.11}
\begin{tabular*}{\linewidth}{@{\extracolsep{\fill}}lccc@{}}
\toprule Setting & Groups & \textsc{Alpha} leader & \textsc{PACE} (finite) \\ \midrule
\textsf{A-R} & 16 & $3.44\;[3.06, 3.87]$ & $6.14\;[5.41, 6.86]$ \\
\textsf{A-N} & 16 & $5.78\;[4.75, 7.18]$ & $11.95\;[10.58, 13.36]$ \\
\textsf{B-R} & 32 & $7.43\;[6.95, 7.93]$ & $4.81\;[4.16, 5.49]$ \\
\textsf{B-N} & 32 & $12.75\;[11.70, 13.88]$ & $13.27\;[12.17, 14.33]$ \\
\bottomrule\end{tabular*}
\end{table}

\paragraph{Do a few groups account for the gains?}
Each score table covers one model group on one benchmark. Averaging over $32$ replays per table, \textsc{Refresh} uses fewer queries than \textsc{Racing-EBS}, \textsc{PPR}, \textsc{Paired}, and \textsc{Alpha} leader on all $464$ tables. It uses fewer queries than finite \textsc{PACE} on $406$ tables ($87.5\%$) and more on the remaining $58$ (last column of Table~\ref{tab:archive}).

\paragraph{Results by benchmark.}
The four settings cover $6$, $5$, $5$, and $4$ test benchmarks, respectively, because nearby groups hold out the grouping benchmark. \textsc{Refresh} has a lower mean query fraction than finite \textsc{PACE} in all $20$ combinations (Table~\ref{tab:tasks}).

The largest reduction occurs on \textsf{WinoGrande} in \textsf{B-N}. Evaluating all $12$ models on its $1{,}267$ questions takes $15{,}204$ queries. Over $1{,}024$ replays, \textsc{Refresh} reduces the mean query fraction from $82.47\%$ to $61.38\%$, saving about $3{,}207$ queries per run.

\paragraph{Error rates.}
We count an error only if the selected model's full-benchmark mean falls below the maximum. In $14{,}848$ replays, \textsc{Refresh} makes $29$ errors ($0.20\%$), finite \textsc{PACE} makes $22$ ($0.15\%$), and \textsc{Alpha} leader makes $2$ ($0.01\%$). All three empirical error rates are below $5\%$ (Table~\ref{tab:tasks}). Lemma~\ref{lem:valid} bounds the error probability of \textsc{Refresh} on each fixed table.

Of the $29$ errors by \textsc{Refresh}, $18$ occur when the top two models differ by $(0,1]$ percentage points and $10$ when they differ by $(1,5]$ points. One error occurs in a group with a tie for first place (Table~\ref{tab:gap}).

\paragraph{Nonbinary scores.}
We also replay evaluations on \textsf{TruthfulQA}, where about $96\%$ of scores lie strictly between $0$ and $1$. Relative to \textsc{IID-Refresh}, \textsc{Refresh} reduces the mean query fraction from $21.87\%$ to $17.87\%$ in random groups and from $41.06\%$ to $31.73\%$ in nearby groups (Table~\ref{tab:tqa_iid}).

We also construct $500$ tables with $6$ questions and $4$ models each and enumerate all $720$ question orders per table. On every table, the error rates of \textsc{Refresh} ($\alpha=0.20$) and \textsc{Mix} ($\alpha=0.05$) stay within their respective limits.

\begin{table*}[t]
\centering
\caption{How each design choice affects query cost. The first line of each cell gives the extra query fraction of the variant relative to \textsc{Refresh} (percentage points). The second gives the paired $95\%$ cluster bootstrap confidence interval. All three variants use the full algorithm as the reference.}
\label{tab:ablation}
\small\setlength{\tabcolsep}{2pt}
\begin{tabular*}{\linewidth}{@{\extracolsep{\fill}}lcccc@{}}
\toprule
Change to the full algorithm & \textsf{A-R} & \textsf{A-N} & \textsf{B-R} & \textsf{B-N} \\ \midrule
\shortstack[l]{Remove the finite population correction\\[2pt]\footnotesize\textsc{IID-Refresh}} & \shortstack{$6.80$\\[2pt]\scriptsize$[6.07, 7.55]$} & \shortstack{$12.86$\\[2pt]\scriptsize$[11.48, 14.31]$} & \shortstack{$5.79$\\[2pt]\scriptsize$[5.12, 6.48]$} & \shortstack{$14.34$\\[2pt]\scriptsize$[13.24, 15.41]$} \\[4pt]
\shortstack[l]{Fit weights only once\\[2pt]\footnotesize\textsc{Mix}} & \shortstack{$0.19$\\[2pt]\scriptsize$[0.16, 0.22]$} & \shortstack{$0.26$\\[2pt]\scriptsize$[0.20, 0.32]$} & \shortstack{$0.17$\\[2pt]\scriptsize$[0.14, 0.19]$} & \shortstack{$0.41$\\[2pt]\scriptsize$[0.36, 0.46]$} \\[4pt]
\shortstack[l]{Compare with one rival\\[2pt]\footnotesize\textsc{OneRefresh}} & \shortstack{$0.05$\\[2pt]\scriptsize$[0.03, 0.08]$} & \shortstack{$0.10$\\[2pt]\scriptsize$[0.06, 0.13]$} & \shortstack{$0.10$\\[2pt]\scriptsize$[0.08, 0.12]$} & \shortstack{$0.23$\\[2pt]\scriptsize$[0.17, 0.31]$} \\[4pt]
\bottomrule\end{tabular*}
\end{table*}

\subsection{Which Design Choices Save Queries?}
We hold model groups and question orders fixed and remove one component at a time. Of the finite population correction, weight updates, and joint comparisons, \textbf{the finite population correction saves the most queries}, especially in nearby groups (Table~\ref{tab:ablation}).

\paragraph{Accounting for the remaining questions.}
Closely matched models often remain active well past the halfway point. As the number of remaining questions shrinks, unseen scores have less scope to overturn an observed lead.

\textsc{IID-Refresh} omits the adjustment to score differences, the $N/r$ multiplier, and the elimination rule based on the remaining question count. Relative to this variant, \textsc{Refresh} saves $6.80$ and $5.79$ percentage points in the two random settings and $12.86$ and $14.34$ points in the two nearby settings. The effect persists with a single weight fit. On \textsf{WinoGrande} in \textsf{B-N}, the correction reduces the mean query fraction of \textsc{Mix} from $84.18\%$ to $61.96\%$ (Appendix~\ref{app:nonbinary}).

\paragraph{Joint comparisons and weight updates.}
Fitting the weights only once (\textsc{Mix}) increases the mean query fraction by $0.17$--$0.41$ percentage points. Updating the weights but using only the current leader (\textsc{OneRefresh}) increases it by $0.05$--$0.23$ points.

Against \textsc{OneRefresh}, \textsc{Refresh} uses fewer queries on $307$ tables, ties on $54$, and uses more on $103$ (Table~\ref{tab:archive}).

Why are the gains larger in Figure~\ref{fig:empirical}b? It covers only the eight weak models in each complementary group of Section~\ref{sec:synth} ($\alpha=0.01$). Including all twelve models reduces the savings from $1.21$--$1.64$ to $0.80$--$1.09$ percentage points (Table~\ref{tab:realfront}). Table~\ref{tab:ablation} includes all models in unscreened random and nearby groups ($\alpha=0.05$). By Theorem~\ref{thm:pairwise}, joint comparisons cannot reduce the best model's asymptotic query fraction.

\paragraph{Allocating the error budget.}
Lemma~\ref{lem:valid} allows every model to use the same elimination threshold $1/\alpha$. Raising only the threshold of \textsc{Mix} to $K/\alpha$ (\textsc{Split}) increases the mean query fraction by $4.31$--$4.58$ percentage points in random groups and $6.81$--$6.86$ points in nearby groups (Table~\ref{tab:extra}). See Table~\ref{tab:sens} for sensitivity results.

\par\vfill\newpage
\begin{figure}[t]
\centering
\includegraphics[width=0.86\linewidth]{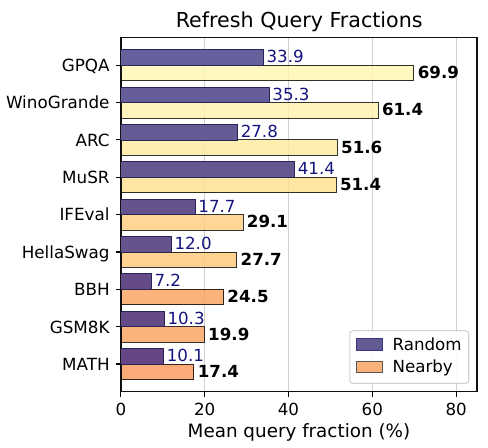}
\caption{Mean query fraction (\%) of \textsc{Refresh} in random and nearby groups.}
\label{fig:near}
\end{figure}

\subsection{Does a 40\% Budget Suffice on Every Run?}
Both nearby settings have mean query fractions close to $40\%$, yet individual runs vary widely. In \textsf{A-N}, \textsc{Refresh} queries $38.47\%$ of the table on average but exceeds a $40\%$ budget in $41.60\%$ of replays. In \textsf{B-N}, it exceeds that budget in $49.17\%$ of replays.

\paragraph{Gap between the top two models.}
On all nine benchmarks in Figure~\ref{fig:near}, nearby groups require more queries on average than random groups. When the top two models differ by more than $5$ percentage points, \textsc{Refresh} queries only $10.98\%$ and $6.32\%$ of the two archives' score tables on average, with no errors in $3{,}104$ replays. For gaps in $(0,1]$ percentage points, these fractions rise to $45.48\%$ and $37.03\%$ (Table~\ref{tab:gap}).

\par\vfill\newpage
\noindent\textbf{Fixed budgets.}
With a cap of $40\%$ of the table, \textsc{SySRs} \citep{lyu2026} spends nearly the full budget in both nearby settings and yields error rates of $10.70\%$ and $11.35\%$. We also test \textsc{Capped Mix}, which selects the current leader when the remaining budget cannot cover another round. It queries just $28.78\%$ and $30.69\%$ of the table on average, with error rates of $16.33\%$ and $17.65\%$, respectively (Figure~\ref{fig:regimes} and Table~\ref{tab:hardcap}). In both settings, simply truncating \textsc{Mix} leaves budget unused and yields more errors than \textsc{SySRs}.

\section{Conclusion}
\label{sec:conclusion}
We introduced \textsc{Refresh}, a synchronous elimination algorithm. Its optimal comparison weights follow from a query lower bound for each model. \textsc{Refresh} periodically updates these weights from observed paired score differences. It controls the error probability on every fixed score table and simultaneously attains all per-model lower bounds in our asymptotic regime. When strong models make complementary errors, joint comparisons can eliminate weak models earlier, reducing query cost while preserving the optimal asymptotic number of rounds.

When choosing a model to deploy on a new task, practitioners can set an error tolerance in advance and let \textsc{Refresh} decide when to stop evaluating each model from its scores on shared questions. This requires no historical evaluations. \textsc{Refresh} achieves the lowest mean query fraction in all four main settings. Even in the two nearby settings with closely matched candidates, it uses about $60\%$ fewer calls on average than exhaustive evaluation at a target error probability of $5\%$.

\clearpage
\bibliography{refs}

\begin{thebibliography}{16}
\providecommand{\natexlab}[1]{#1}
\providecommand{\url}[1]{\texttt{#1}}
\expandafter\ifx\csname urlstyle\endcsname\relax
  \providecommand{\doi}[1]{doi: #1}\else
  \providecommand{\doi}{doi: \begingroup \urlstyle{rm}\Url}\fi

\bibitem[Audibert et~al.(2010)Audibert, Bubeck, and Munos]{audibert2010}
Audibert, J.-Y., Bubeck, S., and Munos, R.
\newblock Best arm identification in multi-armed bandits.
\newblock In \emph{Proceedings of the 23rd Conference on Learning Theory
  (COLT)}, pp.\  41--53, 2010.

\bibitem[Bardenet \& Maillard(2015)Bardenet and Maillard]{bardenet2015}
Bardenet, R. and Maillard, O.-A.
\newblock Concentration inequalities for sampling without replacement.
\newblock \emph{Bernoulli}, 21\penalty0 (3):\penalty0 1361--1385, 2015.

\bibitem[Chen \& Ghahramani(2016)Chen and Ghahramani]{chen2016}
Chen, Y. and Ghahramani, Z.
\newblock Scalable discrete sampling as a multi-armed bandit problem.
\newblock In \emph{Proceedings of the 33rd International Conference on Machine
  Learning (ICML)}, pp.\  2492--2501, 2016.

\bibitem[Garivier \& Kaufmann(2016)Garivier and Kaufmann]{garivier2016}
Garivier, A. and Kaufmann, E.
\newblock Optimal best arm identification with fixed confidence.
\newblock In \emph{Proceedings of the 29th Conference on Learning Theory
  (COLT)}, pp.\  998--1027, 2016.

\bibitem[Gupta et~al.(2021)Gupta, Joshi, and Ya{\u{g}}an]{gupta2021}
Gupta, S., Joshi, G., and Ya{\u{g}}an, O.
\newblock Best-arm identification in correlated multi-armed bandits.
\newblock \emph{IEEE Journal on Selected Areas in Information Theory},
  2\penalty0 (2):\penalty0 549--563, 2021.

\bibitem[Hoeffding(1963)]{hoeffding1963}
Hoeffding, W.
\newblock Probability inequalities for sums of bounded random variables.
\newblock \emph{Journal of the American Statistical Association}, 58\penalty0
  (301):\penalty0 13--30, 1963.

\bibitem[Kuang \& Xia(2026)Kuang and Xia]{kuang2026}
Kuang, Q. and Xia, Y.
\newblock Anytime-valid model evaluation with selective queries: {T}op-{K}
  identification and target qualification.
\newblock \emph{arXiv preprint arXiv:2611.37108}, 2026.

\bibitem[Lyu et~al.(2026)Lyu, Nejma, Wegel, Yang, and Dorner]{lyu2026}
Lyu, Z., Nejma, C., Wegel, T., Yang, F., and Dorner, F.~E.
\newblock Cutting {LLM} evaluation costs with {SySRs}: A bandit algorithm that
  provably exploits model similarity.
\newblock In \emph{Proceedings of the 43rd International Conference on Machine
  Learning (ICML)}, pp.\  83945--83983, 2026.

\bibitem[Maia~Polo et~al.(2024)Maia~Polo, Weber, Choshen, Sun, Xu, and
  Yurochkin]{maiapol2024}
Maia~Polo, F., Weber, L., Choshen, L., Sun, Y., Xu, G., and Yurochkin, M.
\newblock {tinyBenchmarks}: Evaluating {LLMs} with fewer examples.
\newblock In \emph{Proceedings of the 41st International Conference on Machine
  Learning (ICML)}, pp.\  34303--34326, 2024.

\bibitem[Stark(2023)]{stark2023}
Stark, P.~B.
\newblock {ALPHA}: Audit that learns from previously hand-audited ballots.
\newblock \emph{The Annals of Applied Statistics}, 17\penalty0 (1):\penalty0
  641--679, 2023.

\bibitem[Tolochinsky et~al.(2026)Tolochinsky, Tenzer, and
  Romano]{tolochinsky2026}
Tolochinsky, E., Tenzer, Y., and Romano, Y.
\newblock Valid best-model identification for {LLM} evaluation via low-rank
  factorization.
\newblock In \emph{Advances in Neural Information Processing Systems
  (NeurIPS)}, 2026.
\newblock arXiv:2605.10405.

\bibitem[Vivek et~al.(2024)Vivek, Ethayarajh, Yang, and Kiela]{vivek2024}
Vivek, R., Ethayarajh, K., Yang, D., and Kiela, D.
\newblock Anchor points: Benchmarking models with much fewer examples.
\newblock In \emph{Proceedings of the 18th Conference of the European Chapter
  of the Association for Computational Linguistics (EACL)}, pp.\  157--176,
  2024.

\bibitem[Waudby-Smith \& Ramdas(2020)Waudby-Smith and Ramdas]{waudby2020}
Waudby-Smith, I. and Ramdas, A.
\newblock Confidence sequences for sampling without replacement.
\newblock In \emph{Advances in Neural Information Processing Systems
  (NeurIPS)}, volume~33, pp.\  20204--20214, 2020.

\bibitem[Waudby-Smith \& Ramdas(2024)Waudby-Smith and Ramdas]{waudby2024}
Waudby-Smith, I. and Ramdas, A.
\newblock Estimating means of bounded random variables by betting.
\newblock \emph{Journal of the Royal Statistical Society Series B: Statistical
  Methodology}, 86\penalty0 (1):\penalty0 1--27, 2024.

\bibitem[Wu et~al.(2026)Wu, Nair, and Cand{\`e}s]{wu2026}
Wu, S., Nair, Y., and Cand{\`e}s, E.~J.
\newblock Efficient evaluation of {LLM} performance with statistical
  guarantees.
\newblock \emph{arXiv preprint arXiv:2601.20251}, 2026.

\bibitem[Zhou et~al.(2025)Zhou, Belardi, Wu, Zhang, Gomes, Sun, and
  Weinberger]{zhou2025}
Zhou, J.~P., Belardi, C.~K., Wu, R., Zhang, T., Gomes, C.~P., Sun, W., and
  Weinberger, K.~Q.
\newblock On speeding up language model evaluation.
\newblock In \emph{International Conference on Learning Representations
  (ICLR)}, 2025.

\end{thebibliography}
\bibliographystyle{icml2027}
\appendix
\onecolumn
\raggedbottom
\setlength{\parskip}{4pt plus 0.5pt minus 0.4pt}
\begingroup
\definecolor{contentsblue}{rgb}{0.03,0.06,0.68}
\hypersetup{linkcolor=contentsblue}
\section*{Appendix Contents}\label{app:contents}
\par\setlength{\parindent}{0pt}\setlength{\parskip}{0pt}
\fontsize{11}{17.2}\selectfont
\newcommand{\AppMajor}[2]{%
  \par\addvspace{5pt}\noindent\hbox to \linewidth{\bfseries
  \hyperref[#1]{\makebox[2.5em][l]{\ref*{#1}}#2}\hfill
  \hyperref[#1]{\textcolor{black}{\pageref*{#1}}}}\par}
\newcommand{\AppMinor}[2]{%
  \noindent\hbox to \linewidth{\hskip 2.5em
  \hyperref[#1]{\makebox[3.55em][l]{\ref*{#1}}#2}\hskip.25em
  \leaders\hbox to .80em{\hss.\hss}\hfill
  \hyperref[#1]{\textcolor{black}{\makebox[1.8em][r]{\pageref*{#1}}}}}\par}
\vspace{6pt}
\AppMajor{app:measure}{Proof of the Lower Bound in Theorem~\ref*{thm:sharp}}
\AppMinor{app:alternative}{Constructing the Alternative Score Table}
\AppMinor{app:prefix}{The Prefix Likelihood Ratio}
\AppMinor{app:early}{Bounding the Probability of Early Elimination}
\AppMajor{app:attain}{Proof of Achievability in Theorem~\ref*{thm:sharp}}
\AppMinor{app:weights}{Consistency of the Comparison Weights}
\AppMinor{app:notearly}{Ruling Out Early Elimination}
\AppMinor{app:optimal}{Attaining the Query Lower Bound}
\AppMinor{app:mix}{The Single-Fit Variant}
\AppMinor{app:solver}{Coordinate Descent Solver}
\AppMajor{app:pairs}{Pairwise Comparisons and the Top Two Models}
\AppMinor{app:pairproof}{Proof of Theorem~\ref*{thm:pairwise}}
\AppMinor{app:binary}{When Do Joint Comparisons Save Queries on Binary Score Tables?}
\AppMinor{app:twofinal}{When Only the Top Two Models Are Close}
\AppMajor{app:protocol}{Experimental Design and Baseline Implementations}
\AppMinor{app:groups}{Evaluation Archives and Model Groups}
\AppMinor{app:metrics}{Query Cost, Errors, and Interval Estimates}
\AppMinor{app:synthetic}{Synthetic Score Tables}
\AppMinor{app:multireal}{Selecting Complementary Groups on Public Benchmarks}
\AppMinor{app:paceimpl}{Comparison Methods and Implementation}
\AppMajor{app:results}{Full Experimental Results}
\AppMinor{app:complements}{Joint Comparisons in Complementary Groups}
\AppMinor{app:perbenchmark}{Query Cost and Errors by Benchmark}
\AppMinor{app:gap}{Results by Gap Between the Top Two Models}
\AppMinor{app:additional}{Additional Baselines, Model Counts, and Error Probability Bounds}
\AppMinor{app:nonbinary}{Nonbinary Scores and the Finite Population Correction}
\AppMajor{app:robust}{Fixed Budgets and Robustness}
\AppMinor{app:hardbudget}{Model Selection Under a Fixed Budget}
\AppMinor{app:settings}{Parameter Sensitivity of the Single-Fit Variant}
\AppMinor{app:runtime}{Computational Cost of Scheduling Evaluations}
\endgroup

\clearpage
\begingroup
\setlength{\abovedisplayskip}{6pt plus 1pt minus 1pt}
\setlength{\belowdisplayskip}{6pt plus 1pt minus 1pt}
\setlength{\abovedisplayshortskip}{2pt}
\setlength{\belowdisplayshortskip}{4pt}

\section{Proof of the Lower Bound in Theorem~\ref{thm:sharp}}
\label{app:measure}

Assume~\eqref{eq:local} and a fixed finite alphabet. Consider any sequence of synchronous policies satisfying~\eqref{eq:validity}. Fix a suboptimal model $i\ne b$ and $0<s<f_i$, and let $n=\lfloor sN\rfloor$. We prove that $\mathbb P_X(T_i\le n)\to0$. The key is to construct an alternative score table on which $i$ is the unique best model but whose first $n$ rows are hard to distinguish from those of $X$.

\subsection{Constructing the Alternative Score Table}\label{app:alternative}

Since $s<f_i$, we can choose $z$ in the relative interior of $\mathcal W_i$ close enough to the projection of $g$ that $\frac{s}{1-s}\|z-g\|_{V^{-1}}^2<1$. We adjust the number of occurrences of each row pattern so that the centered mean of the alternative table divided by $\delta$ converges to $z$.

Let $n_x$ count the rows of $X$ with pattern $x\in\mathcal X\subset[0,1]^K$, and write $u_x=Px$. Since $\mathcal X$ is finite, every subsequence has a further subsequence along which $n_x/N\to p_x$ for all $x$. We allow $n_x>0$ even when $p_x=0$. By $\delta\to0$ and~\eqref{eq:local}, $\sum_x p_xu_x=\lim P\mu_N=0$ and $\sum_{x:p_x>0}p_xu_xu_x^\top=V$. Set $a=z-g\in H$ and $b_x=p_xu_x^\top V^{-1}a$. Then $\sum_{p_x>0}b_x=0$, $\sum_{p_x>0}b_xu_x=a$, and
\[
\sum_{x:p_x>0} \frac{b_x^2}{p_x} = a^\top V^{-1}\left(\sum_{x:p_x>0} p_x u_x u_x^\top\right) V^{-1} a = \|a\|_{V^{-1}}^2.
\]
For patterns with $p_x>0$, choose integer shifts $\Delta_x=N\delta b_x+O(1)$ by rounding all but the last shift and setting the last one so that $\sum_x\Delta_x=0$. Set $\Delta_x=0$ whenever $p_x=0$. Each adjusted pattern has $n_x=(p_x+o(1))N$ and $|N\delta b_x|=O(\sqrt{N\ell})=o(N)$. Thus, for all sufficiently large $N$, the new counts $\tilde n_x=n_x+\Delta_x$ are nonnegative and sum to $N$. The resulting table $\tilde X$ satisfies
\[
\frac{P\tilde{\mu}_N}{\delta} = \frac{P\mu_N}{\delta} + \frac{1}{N\delta}\sum_{x:p_x>0} \Delta_x u_x = g + a + o(1) = z + o(1).
\]
Since $z$ lies in the relative interior of $\mathcal W_i$, model $i$ is the unique best model on $\tilde X$ for all sufficiently large $N$.

\subsection{The Prefix Likelihood Ratio}\label{app:prefix}

Let $J_x$ count the occurrences of pattern $x$ among the first $n$ rows. The multivariate hypergeometric variance formula gives $J_x=sn_x+O_P(\sqrt N)$. With probability tending to one, both tables therefore have $\Omega(N)$ rows left for each adjusted pattern. The falling factorials for unchanged patterns cancel in the likelihood ratio. Taking the log ratio of the probabilities that $X$ and $\tilde X$ generate the same ordered prefix gives
\[
L_n = -\sum_{x:p_x>0} \sum_{a'=0}^{J_x - 1} \log\left(1 + \frac{\Delta_x}{n_x - a'}\right).
\]
Comparing the sums with their integrals gives $\sum_{a'=0}^{J_x-1} \frac{1}{n_x - a'} = -\log(1 - s) + O_P(N^{-1/2})$ and $\sum_{a'=0}^{J_x-1} \frac{1}{(n_x - a')^2} = \frac{s}{(1 - s)n_x} + O_P(N^{-3/2})$. We expand $\log(1 + u) = u - u^2/2 + O(|u|^3)$ for $|u| = O(\delta)$. The leading deterministic contribution from the linear term cancels because $\sum \Delta_x = 0$. The remaining random contribution is $O_P(\sqrt{\ell}) = o_P(\ell)$, and the cubic remainder is $O(N\delta^3) = o(\ell)$. The quadratic term gives the leading term in~\eqref{eq:llr},
\[
\frac{s}{2(1-s)}\sum_{x:p_x>0} \frac{\Delta_x^2}{n_x} + o_P(\ell) = \ell \frac{s}{1-s}\|a\|_{V^{-1}}^2 + o_P(\ell).
\]

\subsection{Bounding the Probability of Early Elimination}\label{app:early}

Call a prefix typical if $|J_x/n_x-s|\le\delta\ell^{-1/4}$ for every pattern with $p_x>0$. By Chebyshev's inequality and a finite union bound, the probability of an atypical prefix is $O(\ell^{-1/2})=o(1)$. On typical prefixes, the errors in the harmonic sum estimates are uniformly $o(\delta)$.

Consider an event $E$ that the policy can determine by round $n$. Given the full score prefix $y$, let $r(y)$ be the probability of $E$ over the policy's private random seed. Write $p(y),q(y)$ for the probabilities of $y$ under $X$ and $\tilde X$, respectively. Choose $0<\kappa<1-\frac{s}{1-s}\|a\|_{V^{-1}}^2$ and set $G=\{y:p(y)\le e^{(1-\kappa)\ell}q(y)\}$. Multiplying this inequality by $r(y)$ and summing over $G$ gives
\[
\mathbb{P}_X(E) \le e^{(1-\kappa)\ell}\mathbb{P}_{\tilde{X}}(E) + \mathbb{P}_X(G^c),
\]
where $\mathbb P_X(G^c)=o(1)$ by~\eqref{eq:llr}. This bound includes prefixes that are possible under $X$ but impossible under $\tilde X$.

Take $E_n=\{T_i\le n,\ \hat{\imath}\ne i\}$. Since elimination is irreversible, the full scores on the first $n$ rows and the random seed determine $E_n$. Model $i$ is uniquely best on $\tilde X$, so~\eqref{eq:validity} gives $\mathbb P_{\tilde X}(E_n)\le e^{-\ell}$. Hence $\mathbb P_X(E_n)\le e^{-\kappa\ell}+o(1)$. Adding $\mathbb P_X(\hat{\imath}=i)\le e^{-\ell}$ yields $\mathbb P_X(T_i\le n)\to0$. This conclusion holds along every subsequence with convergent pattern frequencies and thus for the full sequence. The last step of Section~\ref{sec:lower} gives the simultaneous lower bound for all models.

\section{Proof of Achievability in Theorem~\ref{thm:sharp}}
\label{app:attain}

We show that \textsc{Refresh} attains the query fractions in Theorem~\ref{thm:sharp} simultaneously for all models. We require only that the bounded score tables $X\in[0,1]^{N\times K}$ satisfy~\eqref{eq:local}. We first prove consistency of the fitted weights, then bound the probabilities of eliminating a model too early or too late. In the random order of the questions, let $X_t$ denote the full score vector for question $t$ and $\mathcal G_t$ the full history through round $t$. Fix a suboptimal model $i\ne b$.

\subsection{Consistency of the Comparison Weights}\label{app:weights}

Let $D_t=A_iX_t\in[-1,1]^{K-1}$. First consider the full vectors of score differences in the first $m=\lceil0.10N/\sqrt{1+\ell}\rceil$ rounds. The sample mean under sampling without replacement has error $O_P(m^{-1/2})$. Since $m\delta^2\to\infty$, we have
\[
\frac{1}{m\delta}\sum_{t=1}^m D_t \xrightarrow{P} h_i, \qquad \frac{1}{m}\left(8I + \sum_{t=1}^m D_t D_t^\top\right) \xrightarrow{P} M_i \succ 0.
\]
In~\eqref{eq:fit}, set $v=\delta q$, subtract $m$ from the objective, and divide by $m\delta^2$. The resulting function converges in probability to $q^\top M_iq-2q^\top h_i$ uniformly on compact subsets of $\mathbb R_+^{K-1}$. Since $M_i\succ0$ and the minimizer is unique, the first fit satisfies $\hat v_i/\delta\xrightarrow{P}q_i$.

For any fixed $0<s<1$, summing Chebyshev bounds over the fitting times $t=m,2m,4m,\ldots\le sN$ bounds the probability of any deviation larger than $\epsilon\delta$ by $O(1/(\epsilon^2m\delta^2))=o(1)$. A finite union bound over all possible subsets of rivals gives uniform convergence of the rescaled weights across fits to the solution of~\eqref{eq:dual} restricted to the corresponding subset. If the subset contains $\mathcal S_i$, padding the solution with zeros recovers $q_i$.

\subsection{Ruling Out Early Elimination}\label{app:notearly}

For $t\le\lfloor sN\rfloor$, the first and second moments of the score differences on the remaining questions are martingales with respect to $\mathcal G_t$, with terminal variances of order $O(1/N)$. By Doob's maximal inequality, their maximum deviations from their initial values are $O_P(N^{-1/2})$. In particular, $(S_j-S_i)/r=O_P(\delta)$ uniformly, so the cumulative score gap rule does not trigger elimination with high probability. Let $Y_{t+1}$ be the full vector of corrected score differences in~\eqref{eq:score}. Then
\[
\mathbb{E}[Y_{t+1} \mid \mathcal{G}_t] = \frac{\delta(h_i + o(1))}{1 - t/N}, \qquad \mathbb{E}[Y_{t+1} Y_{t+1}^\top \mid \mathcal{G}_t] = M_i + o_P(1).
\]

First consider the seven betting accounts that compare $i$ with the current leader. For fixed $s<1$, let $R$ be the one-step multiplier of any such account. Whenever the account bets, $R$ is bounded and, with high probability, the bounds $\mathbb E[R-1\mid\mathcal G_t]=O(\delta)$ and $\mathbb E[(R-1)^2\mid\mathcal G_t]\ge c_s>0$ hold uniformly. The second bound follows from positive definiteness of $V$ on $H$ and the fixed finite set of positive weights. On the bounded range of $R$, we have $\sqrt R\le1+(R-1)/2-c'_s(R-1)^2$ for some $c'_s>0$. Thus the square root of the account balance is a nonnegative supermartingale until the first time either bound fails. The same holds when the account holds cash, since $R=1$. Ville's inequality and a finite union bound show that the maximum ratio of current to initial balance over all leader accounts and all these rounds is $O_P(1)$. In particular, all models complete the first $m$ rounds with high probability.

Now consider the joint comparison account. Let $v_t$ denote the most recent fitted weights with the coordinates of subsequently eliminated rivals set to zero, and let $q_t=v_t/\delta$. Uniform consistency gives $\max_{m\le t\le sN}\|q_t\|=O_P(1)$. Thus $L_i(v_t)=O_P(\delta)$, and the cap in~\eqref{eq:factor} is inactive with high probability. Stop updating the account when $i$ exits or at round $\lfloor sN\rfloor$, whichever comes first. A second-order expansion gives the conditional mean of the one-step log multiplier as
\[
\frac{\delta^2}{(1-t/N)^2}\left(q_t^\top h_i-\tfrac12 q_t^\top M_i q_t+o_P(1)\right).
\]
Stopping also when the rescaled weights exceed a fixed bound gives cumulative conditional variance $O(N\delta^2)$, maximum martingale fluctuation $O_P(\sqrt\ell)=o_P(\ell)$, and total cubic remainder $O(N\delta^3)=o(\ell)$. Since $N\delta^2=2\ell$, equations~\eqref{eq:dual} and~\eqref{eq:compslack} bound the log growth of the account relative to its initial balance up to this time by
\[
2\ell\max_{q\ge0}\left(q^\top h_i-\tfrac12 q^\top M_i q\right)\frac{s}{1-s}+o_P(\ell)
=\ell d_i^2\frac{s}{1-s}+o_P(\ell).
\]
If $s<f_i$, the leading term is strictly less than $\ell$. Combining this estimate with the bound for the leader accounts and Lemma~\ref{lem:valid} yields $\mathbb P(T_i\le\lfloor sN\rfloor)\to0$.

\subsection{Attaining the Query Lower Bound}\label{app:optimal}

Choose $f_i<s<1$ with $s<f_j$ for every $j\in\mathcal S_i\setminus\{b\}$. Lemma~\ref{lem:support} guarantees that such an $s$ exists. By the preceding bound and the error guarantee for the best model, all supporting rivals remain available with high probability until $i$ exits or round $\lfloor sN\rfloor$, whichever comes first. Throughout this period after the first fit, $q_t=q_i+o_P(1)$ uniformly. If $i$ is still active at the end of that round, the expansion above gives~\eqref{eq:loggrow}, whose leading term strictly exceeds $\ell$. With high probability, the log growth then exceeds $\ell+\log 10$, enough for the joint account with initial balance $0.1$ to trigger elimination. Thus $\mathbb P(T_i>\lfloor sN\rfloor)\to0$. Letting $s\downarrow f_i$ and applying the early elimination bound gives $\mathbb P(|T_i/N-f_i|>\epsilon)\to0$ for every $i\ne b$ and every $\epsilon>0$.

With probability tending to one, the best model $b$ remains active until the end, in which case $T_b=\max_{i\ne b}T_i$. Since $f_b=\max_{i\ne b}f_i$ and $K$ is fixed, $T_i/N\xrightarrow{P}f_i$ simultaneously for all models. The bound $0\le T_i/N\le1$ also gives $\mathbb E[T_i/N]\to f_i$. Summing over models yields~\eqref{eq:totalfrac}.

\subsection{The Single-Fit Variant}\label{app:mix}

For \textsc{Mix}, consistency of the first fit suffices. As long as all supporting rivals remain available, setting the weights of eliminated rivals to zero leaves the rescaled limit $q_i$ unchanged. Both bounds above and Lemma~\ref{lem:valid} still apply, so \textsc{Mix} has the same asymptotic query fractions and finite-sample guarantee on the error probability.

\subsection{Coordinate Descent Solver}\label{app:solver}

Let $F_k$ denote the rescaled quadratic objective at fit $k$ and $d=|A|-1$. Suppose that the eigenvalues of every principal submatrix of the Hessian lie in $[\rho, L]$ with $0 < \rho < L$. We initialize cyclic nonnegative coordinate descent at zero and use $64 + \lceil\log(N+1)\rceil$ sweeps with tolerance $10^{-10}/N$. Each sweep from $x$ to $y$ decreases the objective by at least $\frac{\rho}{2}\|y-x\|^2$ and satisfies $F_k(y) - F_k(x^\star) \le \frac{dL^2}{2\rho}\|y-x\|^2$. Thus the optimality gap contracts geometrically with factor at most $dL^2/(\rho^2 + dL^2) < 1$.

\section{Pairwise Comparisons and the Top Two Models}
\label{app:pairs}

We first prove Theorem~\ref{thm:pairwise}, then characterize when joint comparisons strictly reduce query cost on binary score tables. Finally, we give a two-stage policy that attains~\eqref{eq:twofinal}.

\subsection{Proof of Theorem~\ref{thm:pairwise}}\label{app:pairproof}

\begin{proof}
\emph{Lower bound.} Fix $i\ne b$ and $0<s<p_i$. For each $j\ne i$, it suffices to construct an alternative table on which $i$ has a higher mean score than $j$. The probability that the pairwise test triggers on this table is at most $\alpha_N$.

Let $D=x_j-x_i$ and $a=[g_j-g_i]_++\eta$ for $\eta>0$. In the construction of Appendix~\ref{app:measure}, take $b_x=-p_xDa/\sigma_{ij}^2$ for patterns with $p_x>0$. Since $D$ has mean zero under $p$, we have $\sum_x b_x=0$ and $\sum_x b_xD=-a$. Thus the rescaled mean score difference between $j$ and $i$ on the alternative table converges to a value at most $-\eta$.

Since $s<p_i$, we can choose $\eta$ small enough that $sa^2/((1-s)\sigma_{ij}^2)<1$. This ratio is the probability limit of the log likelihood ratio for the first $\lfloor sN\rfloor$ rows divided by $\ell$. Applying the change-of-measure argument from Section~\ref{sec:lower} to $\{\tau_{ij}\le sN\}$ shows that its probability under the original table tends to zero. A union bound over rivals and the error probability bound $\alpha_N$ on the original table give the lower bound for each suboptimal model. The bound for the best model follows from $p_b=\max_{i\ne b}p_i$.

\emph{Achievability.} For each ordered pair $(i,j)$, fit a scalar weight using~\eqref{eq:fit} and run the test in~\eqref{eq:factor} with threshold $(K-1)/\alpha_N$. Eliminate $i$ as soon as any rival triggers its test. Fix a best model and take a union bound over its $K-1$ tests to obtain~\eqref{eq:validity}.

Suppose rival $j$ attains $c_i$. If $j\ne b$, we must have $c_j<c_i$. Otherwise, some $k$ satisfies $g_k-g_j\ge c_i\sigma_{jk}$. Since $e_j-e_i$ and $e_k-e_j$ are linearly independent, the triangle inequality is strict in the norm induced by $V$. Hence
\[
g_k-g_i\ge c_i(\sigma_{ij}+\sigma_{jk})>c_i\sigma_{ik},
\]
contradicting the definition of $c_i$. Thus $j=b$ or $p_j>p_i$. In either case, $j$ remains available with high probability as $i$ approaches its lower bound. The account growth argument in Appendix~\ref{app:attain} now gives achievability.

\emph{Comparing the bounds.} Since $\mathcal W_i\subseteq\{z\in H:z_i\ge z_j\}$, we have $c_i\le d_i$ and hence $p_i\ge f_i$. Also, $c_i\ge(g_b-g_i)/\sigma_{ib}$. The formula for the total number of rounds following Lemma~\ref{lem:support} therefore gives $p_b\le f_b$, so $p_b=f_b$.
\end{proof}

\subsection{When Do Joint Comparisons Save Queries on Binary Score Tables?}
\label{app:binary}

On a binary score table $X \in \{0,1\}^{N \times K}$, a suboptimal model $i$ satisfies $f_i < p_i$ if and only if $q_{ij} > 0$ for some \emph{suboptimal} rival $j \ne b$. To see why, first observe that if $q_i$ has at least two positive entries, at least one supporting rival must be suboptimal.

Conversely, write $D_k = X_k - X_i \in \{-1,0,1\}$ for the score difference on a single question. Binary scores imply $D_j D_k \le D_j^2$ pointwise, so $(M_i)_{jk} \le (M_i)_{jj}$. If the only positive entry of $q_i$ corresponded to a suboptimal rival $j \ne b$, primal feasibility and complementary slackness would give $g_b - g_i \le (M_i)_{bj} q_{ij} \le (M_i)_{jj} q_{ij} = g_j - g_i$, contradicting the unique optimality of $b$. Thus a positive weight on any suboptimal rival implies that the dual optimum has at least two positive entries. By uniqueness, every solution restricted to a single coordinate then has strictly smaller objective value, giving $f_i < p_i$ by Theorem~\ref{thm:pairwise}.

\par\noindent\begin{minipage}[c]{0.535\linewidth}
\textbf{A four-model construction.} For any integer $k \ge 2$, form all $N = (50k)^4$ tuples in $\{1,\dots,50k\}^4$. Set column $j$ to $1$ exactly when coordinate $j$ does not exceed the corresponding entry of $(25k, 25k-8, 25k-8, 25k-30)$. Under uniform sampling with $\ell = N/(2k^2)$ and $\delta = 1/k$, the limiting contrast covariance is $P/4$, and the rescaled gaps from the best model are $(0, 0.16, 0.16, 0.60)$. All three dual weights for model~$4$ are strictly positive and equal to the entries of $4(0.23, 0.07, 0.07)$. The exact query fractions satisfy $f_4 = 625/1124 < p_4 = 25/43$.
\end{minipage}\hfill
\begin{minipage}[c]{0.43\linewidth}
\centering
\includegraphics[width=.98\linewidth,trim=230bp 17bp 0bp 0bp,clip]{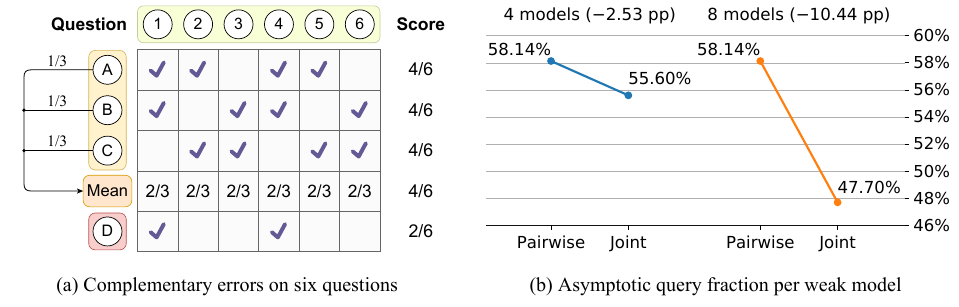}
\captionof{figure}{Optimal asymptotic query fractions for weak models. Joint comparisons save 2.53 and 10.44 percentage points in the two settings, respectively.}
\label{fig:limits}
\end{minipage}\par

\subsection{When Only the Top Two Models Are Close}
\label{app:twofinal}

\textbf{Lower bound for the top two models.} Suppose $(\mu_{N,1}-\mu_{N,2})/\delta\to\tau>0$, the variance of their score difference on the same question converges to $\sigma^2>0$, and all other models $i\notin\{1,2\}$ trail model~1 by at least a constant $\gamma>0$. In the frequency construction of Appendix~\ref{app:measure}, set $b_x=-p_x(x_1-x_2)(\tau+\epsilon)/\sigma^2$. The other models' means change by only $O(\delta)$, and model~2 becomes the unique best model. Letting $\epsilon\downarrow0$ gives the asymptotic lower bound $\sigma^2/(\sigma^2+\tau^2)$ on the query fraction of each of the top two models.

\textbf{Stage one eliminates models with fixed gaps.} The policy splits the initial capital equally between two betting accounts. The first uses the predictable stake $\lambda_t=[(S_j-S_i)/\max(t,1)]_+/8$ to compare $i$ with the leader $j$ chosen before the next draw. The second holds cash until round $m=\lceil N\max(\ell^{-1/2},\sqrt{\ell/N})\rceil$. This choice gives $m=o(N)$, $m\delta^2\ge2\sqrt{\ell}\to\infty$, and $m/\ell\ge\sqrt{N/\ell}\to\infty$. Applying Hoeffding's inequality for sampling without replacement~\citep{hoeffding1963} and taking a union bound over $[\lceil\sqrt m\rceil,m]$ shows that the top two models remain active and lead the field throughout this interval with high probability. For each model with a fixed gap $\Delta_i=\mu_{N,1}-\mu_{N,i}\ge\gamma$, the conditional expected log gain per step is at least $\frac{7}{64}\Delta_i^2-o_P(1)>\gamma^2/16$. Since $\gamma^2m/16\gg\ell$, all such models exit before round $m$ with high probability.

\textbf{Stage two distinguishes the top two models.} Fit the weights for the two remaining models using~\eqref{eq:fit} and deploy the second half of the capital. The account growth argument in Appendix~\ref{app:attain} shows that both models attain the lower bound above. The remaining models account for only $o_P(N)$ queries, so the asymptotic mean query fraction across all models is given by~\eqref{eq:twofinal}.

\par\endgroup

\clearpage
\begingroup\setlength{\parskip}{3pt}
\section{Experimental Design and Baseline Implementations}
\label{app:protocol}
Section~\ref{sec:synth} asks whether joint comparisons eliminate weak models earlier when strong models make complementary errors. We control the score gaps in synthetic tables (Appendix~\ref{app:synthetic}) and use complete score tables from public benchmarks to identify complementary groups (Appendix~\ref{app:multireal}). Section~\ref{sec:exp} evaluates the same method on more general groups, formed either at random or by proximity in score on a held-out benchmark. In both experiments, the algorithms see only the scores they query.

\subsection{Evaluation Archives and Model Groups}\label{app:groups}
Table~\ref{tab:suites} lists the benchmarks, question counts, and groups in Section~\ref{sec:exp}. We replay evaluations from score tables. Each query reveals one model's score on one question. We use the full tables to form groups, count errors, and analyze the results after each run.

\par\medskip\noindent\begin{minipage}{\linewidth}\centering

\captionof{table}{Questions, scores, and groups in the public archives. Each group contains 12 models. The last row tests nonbinary scores separately and is excluded from the main experiment.}\label{tab:suites}

\small\renewcommand{\arraystretch}{1.13}

\begin{tabular*}{\linewidth}{@{\extracolsep{\fill}}llrrccc@{}}
\toprule Archive & Benchmark & Questions $N$ & Models & Scores & Random & Nearby \\ \midrule
A & \textsf{BBH} & 5,761 & 192 & Binary & 16 & 16 \\
A & \textsf{MATH} & 1,324 & 192 & Binary & 16 & 16 \\
A & \textsf{MuSR} & 756 & 192 & Binary & 16 & 16 \\
A & \textsf{GPQA} & 1,192 & 192 & Binary & 16 & 16 \\
A & \textsf{IFEval} & 541 & 192 & Binary & 16 & 16 \\
A & \textsf{MMLU-Pro} & 12,032 & 192 & Binary & 16 & Held out \\
\midrule
B & \textsf{ARC} & 1,172 & 384 & Binary & 32 & 32 \\
B & \textsf{HellaSwag} & 10,042 & 384 & Binary & 32 & 32 \\
B & \textsf{WinoGrande} & 1,267 & 384 & Binary & 32 & 32 \\
B & \textsf{GSM8K} & 1,319 & 384 & Binary & 32 & 32 \\
B & \textsf{MMLU} & 14,042 & 384 & Binary & 32 & Held out \\
\midrule
B & \textsf{TruthfulQA} & 817 & 384 & $[0,1]$ & 32 & 32 \\
\bottomrule\end{tabular*}

\end{minipage}\par\medskip

\paragraph{Archive A.}
We use the public scores of \citet{wu2026} (revision \texttt{7debecf}). After matching records by model and version and removing incomplete or duplicate records, we sort the 4,423 remaining records chronologically. The first 2,211 form the historical set. Among later records, we retain only publishers absent from this set, keep each publisher's latest record, and sample 192 models with seed 141228.

\paragraph{Archive B.}
We sample 384 of the 395 models in the public archive of \citet{maiapol2024} (revision \texttt{e9a8b10}) with seed 141227. We report \textsf{TruthfulQA} separately. After clipping scores to $[0,1]$, $96.01\%$ of entries lie strictly inside $(0,1)$.

\paragraph{Random and nearby groups.}
Within each archive, we partition a random permutation of the models into disjoint random groups. For nearby groups, we sort models by score on a held-out benchmark and take consecutive blocks. Group membership stays fixed across test benchmarks. The four settings in Table~\ref{tab:archive} yield $16\times6=96$, $16\times5=80$, $32\times5=160$, and $32\times4=128$ score tables, respectively. With 32 permutations per table, the 464 tables give 14,848 runs. All methods share the seed $(20261214,\mathbf 1_A,\mathbf 1_{\rm near},K,l,g,r)$ in the main experiment, where $l,g,r$ index the benchmark, group, and permutation, respectively. We use benchmark index 99 for \textsf{TruthfulQA}.

\subsection{Query Cost, Errors, and Interval Estimates}\label{app:metrics}
For each permutation, we record $100 C/(NK)$. We count an error if the selected model's full-benchmark mean falls strictly below the maximum. Any model tied for first is a correct choice. To guard against rounding errors, we use tolerances of $10^{-9}$ and $10^{-11}$ for differences in total scores on \textsf{TruthfulQA} and in the six-question enumeration, respectively.

For Table~\ref{tab:archive}, we average over benchmarks and permutations within each group. The standard error is the sample standard deviation of the group means divided by the square root of the number of groups. For Tables~\ref{tab:alphaci} and~\ref{tab:ablation}, we draw 10,000 paired bootstrap samples of groups within each setting and report the $2.5\%$ and $97.5\%$ quantiles of the differences. For Figure~\ref{fig:empirical}b, we fix the selected group on each benchmark and resample paired question permutations (Appendix~\ref{app:multireal}). We compute all differences from unrounded means.

\clearpage
\noindent\textbf{Exhaustive enumeration on small tables.}
With seed 20261216, we generate 500 score tables of size $6\times4$, cycling through three designs. The first draws entries independently from $\mathrm{Beta}(0.6,0.6)$. The second uses uniform draws, then replaces the second column with the first column minus entrywise uniform noise on $[0,0.03]$, clipping the result to the score range. The third draws scores from $\{0,0.25,0.5,0.75,1\}$ and sets the first two columns equal. For each table, we enumerate all $6!=720$ question orders and measure the error rates of \textsc{Refresh} ($\alpha=0.20$) and \textsc{Mix} ($\alpha=0.05$).

\subsection{Synthetic Score Tables}
\label{app:synthetic}
\paragraph{Four and eight models.}
Given a vector of scaled gaps $\Delta$, we set $p_j=1/2-\delta\Delta_j$. Each binary row pattern $x\in\{0,1\}^K$ has expected count
\[
a_x=N\prod_{j=1}^K p_j^{x_j}(1-p_j)^{1-x_j}.
\]
We allocate $\lfloor a_x\rfloor$ rows to each pattern, then assign the remaining rows to patterns with the largest fractional remainders. This fixes the table before permutation and gives a limiting contrast covariance of $P/4$.

The four-model gap vectors are $(0,0.16,0.16,0.60)$ and $(0,0.45,0.45,0.45)$. Each row of Table~\ref{tab:curve} uses 32 permutations with seed $(15123,h,N,\ell)$, where $h=0,1$ indexes the two vectors. The eight-model experiment in Figure~\ref{fig:empirical}a and Table~\ref{tab:eight} also uses 32 permutations, with gaps $(0,0.02,0.02,0.02,0.60,0.60,0.60,0.60)$, $N=262{,}144$, $\ell=128$, and seed $(19125,r)$.

\paragraph{Controlled experiment with four question types.}
For the \emph{Four types} experiment in Table~\ref{tab:realfront}, we construct a separate score table with four strong and four weak models and divide 8,000 questions equally among four types. Each strong model specializes in a different type, with success probability $0.94$ on its own type and $0.685$ on the others. We add $0.005$ to the first model's probabilities. Each weak model succeeds with probability $0.75-\Delta$. We use $(\alpha,\Delta)=(0.05,0.055)$ and $(0.01,0.065)$ with seed 2026. Both the gap and the error probability bound change, so the results cannot isolate the effect of either parameter.

\subsection{Selecting Complementary Groups on Public Benchmarks}
\label{app:multireal}
In Section~\ref{sec:synth}, we select one group each for \textsf{BBH} and \textsf{MMLU-Pro} from 198 candidates in archive A and one each for \textsf{MMLU} and \textsf{HellaSwag} from 395 candidates in archive B. We keep the full candidate pools to find strong models with complementary errors. The main experiment in Section~\ref{sec:exp} draws 192 and 384 models from the two archives, respectively, and forms groups of 12. We screen for complementarity using signal-to-noise ratios of full-benchmark score differences. During evaluation, algorithms see only the scores revealed each round for the selected group.

\paragraph{Candidate groups.}
We rank the $M$ models by decreasing mean score. Among the first $M-20$ positions, we consider each model with mean in $[0.45,0.88]$ as an anchor. Starting at that position, we take models trailing the anchor by $[0,0.008]$ as strong candidates and by $[0.025,0.045]$ as weak candidates. We skip anchors with fewer than 4 strong or 8 weak candidates. Starting with the anchor, we add the strong candidate that minimizes the sum of its score covariances with the selected models across matched questions, until the strong set $S$ has four members. From the $L$ weak candidates, we take the eight models at zero-based indices $\lfloor h(L-1)/7\rfloor$, $h=0,\ldots,7$, to form $W$.

\paragraph{Selection criterion.}
Let $\bar X_S$ denote the per-question mean score of the four strong models, $\bar\mu_S$ its full-benchmark mean, and $\epsilon=10^{-9}$. For each $i\in W$, we compute
\[
 A_i^{\rm avg}=\frac{(\bar\mu_S-\mu_{N,i})^2}{\max\{\operatorname{Var}_N(\bar X_S-X_i),\epsilon\}},
 \qquad
 B_i^{\rm pair}=\max_j\frac{(\mu_{N,j}-\mu_{N,i})^2}{\operatorname{Var}_N(X_j-X_i)} .
\]
The maximum ranges over group members with higher mean scores than $i$ and score-difference variance above $\epsilon$. We average $A_i^{\rm avg}/B_i^{\rm pair}$ over weak models with $B_i^{\rm pair}>\epsilon$. On each benchmark, we retain the group with the largest average, taking the first in case of ties. This screen uses equal weights. \textsc{Refresh} estimates its own weights during evaluation.

For each group, we use 64 permutations at each of the two values of $\alpha$. With seed $(9900,12,N,\operatorname{round}(10^4\alpha),r)$, we permute models first and questions second. All methods share the same permutations. For Figure~\ref{fig:empirical}b, we hold the group fixed and draw 10,000 bootstrap samples from the 64 paired runs. The intervals capture variation across permutations conditional on the group.

\par\endgroup\clearpage
\subsection{Comparison Methods and Implementation}\label{app:paceimpl}
\begingroup\fontsize{9.4}{10.4}\selectfont
\setlength{\parskip}{2.5pt}\setlength{\abovedisplayskip}{5pt}\setlength{\belowdisplayskip}{5pt}
\setlength{\abovedisplayshortskip}{2pt}\setlength{\belowdisplayshortskip}{3pt}
Table~\ref{tab:methods} summarizes the comparisons and elimination rules. Each method queries all its active models on the same new question each round. After $t$ questions, let $r=N-t$, $g_{ij}=(S_j-S_i)/r$, and $Y_{ij}=X_{t+1,j}-X_{t+1,i}+g_{ij}$. If $S_j-S_i>r$, model $i$ cannot catch $j$ even with the maximum advantage on every remaining question. Methods eliminate models at their own checkpoints and select a model with the highest full-benchmark score if they reach $N$.

\par\smallskip\noindent\begin{minipage}{\linewidth}\centering

\captionof{table}{Comparisons and elimination rules. Doubling checks occur at $2,4,8,\ldots$ and $N$. Appendix~\ref{app:hardbudget} describes the fixed-budget methods.}\label{tab:methods}

\fontsize{8.1}{9.7066}\selectfont\setlength{\tabcolsep}{1.5pt}

\begin{tabular*}{\linewidth}{@{\extracolsep{\fill}}llll@{}}
\toprule Method & Source & Comparison and update & Criterion \\ \midrule
\textsc{Racing-EBS} & \citet{chen2016} & Cumulative leader at doubling checks & Paired gap bound \\
\textsc{PPR} & Based on \citet{waudby2020} & Separate full-benchmark score estimates & Hypergeometric interval \\
\textsc{PACE} (finite) & Adapted from \citet{kuang2026} & Multi-rival projection, FTRL each round & $1/\alpha$ \\
\textsc{Alpha} leader & Based on \citet{stark2023} & Cumulative leader before each draw & $1/\alpha$ \\
\textsc{Kelly}, \textsc{Variance} & This work & Cumulative leader before each draw & $1/\alpha$ \\ \midrule
\textsc{Paired} & This work & Pair accounts, leader at doubling checks & $(K-1)/\alpha$ \\
\textsc{Max} & This work & Largest active rival balance each round & $(K-1)/\alpha$ \\
\textsc{Pool} & This work & Equal weights across all rival accounts & $1/\alpha$ \\
\textsc{Pairs} & This work & One fit per pair, checks every round & $(K-1)/\alpha$ \\ \midrule
\textsc{Leader} & This work & Seven leader accounts only & $1/\alpha$ \\
\textsc{Static}, \textsc{OneRefresh} & This work & One rival, one fit or periodic refits & $1/\alpha$ \\
\textsc{Mix}, \textsc{Refresh} & This work & Multiple rivals, one fit or periodic refits & $1/\alpha$ \\
\textsc{Split} & This work & \textsc{Mix} with error budget split across models & $K/\alpha$ \\
\textsc{IID-Mix}, \textsc{IID-Refresh} & This work & No finite-population correction & $1/\alpha$ \\
\bottomrule\end{tabular*}

\end{minipage}\par\smallskip

\par\noindent\textbf{Confidence bounds.}
For \textsc{Racing-EBS} \citep{bardenet2015,chen2016}, let $J$ count doubling checks strictly before $N$ and set $L=\log(5\max\{J,1\}(K-1)/\alpha)$. Let $v_t$ be the variance of paired score differences from the current leader (divisor $t$). The method eliminates a model if its cumulative deficit exceeds
\[
 \sqrt{2\rho_t v_t L t}+2(7/3+3/\sqrt{2})L,\qquad
 \rho_t=\begin{cases}
 1-(t-1)/N,&t\le N/2,\\
 (1-t/N)(1+1/t),&t>N/2.
 \end{cases}
\]
\textsc{PPR} \citep{waudby2020} inverts the hypergeometric distribution separately for each model. Let $P_c(s)$ be the probability of $s$ correct answers in $t$ draws given $c$ correct answers on the full benchmark. The method retains values of $c$ with $P_c(s)\ge\alpha/[K(t+1)]$ and eliminates a model if its upper bound falls strictly below any other model's lower bound.

\par\noindent\textbf{Comparisons with the leader each round.}
Write $g=g_{ij}<1$. The multiplier is $1+\lambda Y_{ij}$. \textsc{Alpha} leader \citep{stark2023} sets $u=(1-g)/2$, $\eta=\max\{u,[55+(t+S_j-S_i)/2]/(100+t)\}$, and $\lambda=(\eta-u)/(2u(1-u))$. On \textsf{TruthfulQA}, we also cap the stake at $0.99/(1-g)$. \textsc{Kelly} uses ten equally weighted accounts with $\lambda=h/[11(1-g)]$, $h=1,\ldots,10$. \textsc{Variance} sets $\lambda=\min\{0.5/(1-g),0.5\sqrt{2\log(1/\alpha)/[Q_i\log(t+2)]}\}$, initializes $Q_i$ at $1/4$, and adds $1/4$ of the squared observed score difference on the same question after each valid update.

\par\noindent\textbf{Pairwise betting accounts.}
In Table~\ref{tab:archive}, \textsc{Paired} uses the seven fixed weights from Section~\ref{sec:alg} for each ordered pair and checks against the leader at doubling times. \textsc{Max} and \textsc{Pool} use the same seven weights. For each pair, we average the balances across weights, each with multiplier $1+\min\{\lambda N/r,0.99/(1-g)\}Y_{ij}$. \textsc{Pool} retains the final balance for each eliminated rival. In Figure~\ref{fig:empirical}a, \textsc{Pairs} fits each pair once after round $m$ with weight $[S_j-S_i]_+/(8+\sum_{u=1}^m(X_{uj}-X_{ui})^2)$ and checks every round thereafter. Both \textsc{Paired} and \textsc{Pairs} use threshold $(K-1)/\alpha$.

\par\noindent\textbf{Single-rival variants.}
\textsc{OneRefresh} retains the seven leader accounts. At each fit, its additional account estimates a scalar weight for the active rival with the highest cumulative score, replacing $m$ in the preceding formula by the current round. If that rival exits early, the balance stays fixed until the next fit. \textsc{Static} fits only once, at round $m$.

\par\noindent\textbf{Finite-benchmark \textsc{PACE} update.}
We adapt \textsc{PACE} from \citet{kuang2026} to synchronous sampling without replacement and stop querying eliminated models. Restrict vectors to the active set $A$ and let $m$ be the mean over the first $t$ questions, initialized at $\mathbf 1/2$. For $i\in A$, define $C_i=\{v:v_i\ge v_j,\ \forall j\in A\}$ and the Euclidean projection residual $u=m-\Pi_{C_i}m$. The payoff is $Z=2u^\top X_{t+1}/\|u\|_1$, with $Z=0$ if $u=0$. We use the original order-$32$ Taylor approximation to compute the FTRL stake $\lambda\in[0,1/2]$ from past payoffs. Each account starts at $1$ and multiplies its balance by $1+\lambda Z$ each round. We eliminate models reaching $1/\alpha$ in index order, stopping when one remains. On the last question, we select a survivor with the highest full-benchmark score.

\par\noindent\textbf{Error guarantee for finite-benchmark \textsc{PACE}.}
Fix any best model $i$ on the full table. While it remains active, $\mu_{N,A}\in C_i$, so $u^\top\mu_{N,A}\le0$ and $u^\top m=\|u\|_2^2$. Active models share the first $t$ questions, hence $u^\top\mathbb E[X_{t+1}\mid\mathcal F_t]=(Nu^\top\mu_{N,A}-t\|u\|_2^2)/r\le0$. Since $u^\top\mathbf 1=0$, we have $|Z|\le1$. Freezing the balance when $i$ exits or evaluation ends makes its account a nonnegative supermartingale. An error requires eliminating $i$, so Ville's inequality gives~\eqref{eq:validity}.
\par\endgroup
\clearpage
\begingroup\setlength{\parskip}{2pt}
\section{Full Experimental Results}
\label{app:results}
\subsection{Joint Comparisons in Complementary Groups}\label{app:complements}
\textbf{Eight-model experiment.} Table~\ref{tab:eight} supplements Figure~\ref{fig:empirical}a. Appendix~\ref{app:synthetic} describes the score table. Compared with \textsc{Pairs}, \textsc{Refresh} reduces the mean query fraction for the four weak models from $60.84\%$ to $50.19\%$. The four strong models answer nearly all questions, so the reduction across all eight models is from $80.39\%$ to $75.06\%$. The theoretical limits for pairwise and joint comparisons differ by about $10.44$ percentage points for the weak models and $5.22$ points overall.

\par\smallskip\noindent\begin{minipage}{\linewidth}\centering

\captionof{table}{Mean query fraction (\%) with eight models ($N=262{,}144$). We report means $\pm$ standard errors over 32 shared permutations. The last two rows give theoretical limits.}\label{tab:eight}

\small\setlength{\tabcolsep}{13pt}\renewcommand{\arraystretch}{1.03}

\begin{tabular}{@{}lcc@{}}
\toprule
Method & Four weak models (\%) & All eight models (\%) \\
\midrule
\textsc{Pairs} (pairwise tests) & $60.84 \pm 0.51$ & $80.39 \pm 0.26$ \\
\textsc{Leader} (leader accounts only) & $60.89 \pm 0.42$ & $80.42 \pm 0.21$ \\
\textsc{OneRefresh} (one rival, refitted) & $59.27 \pm 0.40$ & $79.60 \pm 0.20$ \\
\textsc{Mix} (one fit) & $58.72 \pm 0.60$ & $79.33 \pm 0.30$ \\
\textbf{\textsc{Refresh} (ours)} & $\mathbf{50.19 \pm 0.32}$ & $\mathbf{75.06 \pm 0.16}$ \\
\midrule
Pairwise limit ($p$) & 58.14 & 79.03 \\
Joint limit ($f$) & 47.70 & 73.81 \\
\bottomrule
\end{tabular}%

\end{minipage}\par\smallskip

\textbf{Complementary groups.} Table~\ref{tab:realfront} reports query fractions for the weak models and the full group under shared question orders. Bold marks the lowest mean in each row. The separate \emph{Four types} experiment uses 8,000 questions, four strong models, and four weak models. Each public benchmark has four strong and eight weak models (Appendix~\ref{app:multireal}). For example, on \textsf{BBH} at $\alpha=0.01$, the reduction from \textsc{OneRefresh} to \textsc{Refresh} falls from 1.64 percentage points for the eight weak models (Figure~\ref{fig:empirical}b) to 1.09 points for all twelve models.

\par\smallskip\noindent\begin{minipage}{\linewidth}\centering

\captionof{table}{Mean query fraction (\%) for weak models and the full group over 64 shared question permutations per setting. Rows labeled \emph{Weak} give means $\pm$ standard errors across permutations. Rows labeled \emph{All} give group means. IID-Ref. and OneRef. denote \textsc{IID-Refresh} and \textsc{OneRefresh}, respectively.}\label{tab:realfront}
\fontsize{8.35}{10.3}\selectfont
\setlength{\tabcolsep}{1.5pt}\renewcommand{\arraystretch}{1.10}
\medmuskip=1.5mu
\begin{tabular*}{\linewidth}{@{\extracolsep{\fill}}lclccccccc@{}}
\toprule
Benchmark & $\alpha$ & Set & \textsc{Pairs} & \textsc{Split} & \textsc{IID-Ref.} & \textsc{Leader} & \textsc{OneRef.} & \textsc{Mix} & \textsc{Refresh} \\
\midrule
Four types & 0.05 & Weak & $13.70\pm 0.43$ & $14.42\pm 0.49$ & $11.96\pm 0.58$ & $11.22\pm 0.55$ & $10.97\pm 0.53$ & $10.53\pm 0.47$ & $\mbox{\bfseries\fontsize{8.65}{9.75}\selectfont 10.51}\pm 0.48$ \\
 &  & All & $51.84$ & $48.17$ & $54.81$ & $42.21$ & $41.63$ & $41.74$ & $\mbox{\bfseries\fontsize{8.65}{9.75}\selectfont 41.50}$ \\
\addlinespace[2.8pt]
 & 0.01 & Weak & $13.56\pm 0.34$ & $14.20\pm 0.46$ & $12.73\pm 0.54$ & $11.96\pm 0.56$ & $11.80\pm 0.51$ & $11.25\pm 0.46$ & $\mbox{\bfseries\fontsize{8.65}{9.75}\selectfont 11.13}\pm 0.45$ \\
 &  & All & $53.26$ & $49.32$ & $56.22$ & $45.31$ & $45.19$ & $45.06$ & $\mbox{\bfseries\fontsize{8.65}{9.75}\selectfont 44.90}$ \\
\midrule
BBH & 0.05 & Weak & $36.04\pm 1.12$ & $41.56\pm 1.11$ & $46.84\pm 1.86$ & $31.19\pm 1.27$ & $29.87\pm 1.18$ & $29.95\pm 1.26$ & $\mbox{\bfseries\fontsize{8.65}{9.75}\selectfont 28.58}\pm 1.10$ \\
 &  & All & $56.98$ & $60.18$ & $64.44$ & $52.32$ & $51.43$ & $51.52$ & $\mbox{\bfseries\fontsize{8.65}{9.75}\selectfont 50.59}$ \\
\addlinespace[2.8pt]
 & 0.01 & Weak & $43.19\pm 1.31$ & $46.18\pm 1.15$ & $62.33\pm 1.87$ & $39.35\pm 1.24$ & $37.96\pm 1.15$ & $38.13\pm 1.19$ & $\mbox{\bfseries\fontsize{8.65}{9.75}\selectfont 36.32}\pm 1.05$ \\
 &  & All & $61.90$ & $63.44$ & $74.88$ & $58.33$ & $57.41$ & $57.55$ & $\mbox{\bfseries\fontsize{8.65}{9.75}\selectfont 56.32}$ \\
\midrule
MMLU-Pro & 0.05 & Weak & $17.59\pm 0.56$ & $18.89\pm 0.71$ & $14.48\pm 0.76$ & $13.18\pm 0.73$ & $12.88\pm 0.70$ & $12.18\pm 0.62$ & $\mbox{\bfseries\fontsize{8.65}{9.75}\selectfont 11.89}\pm 0.56$ \\
 &  & All & $43.06$ & $42.39$ & $42.40$ & $35.24$ & $35.35$ & $34.88$ & $\mbox{\bfseries\fontsize{8.65}{9.75}\selectfont 34.74}$ \\
\addlinespace[2.8pt]
 & 0.01 & Weak & $20.21\pm 0.62$ & $21.93\pm 0.75$ & $20.42\pm 0.88$ & $17.84\pm 0.80$ & $17.45\pm 0.77$ & $16.51\pm 0.68$ & $\mbox{\bfseries\fontsize{8.65}{9.75}\selectfont 16.14}\pm 0.64$ \\
 &  & All & $45.24$ & $45.41$ & $46.75$ & $41.68$ & $41.36$ & $40.69$ & $\mbox{\bfseries\fontsize{8.65}{9.75}\selectfont 40.38}$ \\
\midrule
MMLU & 0.05 & Weak & $16.38\pm 0.50$ & $18.03\pm 0.56$ & $14.12\pm 0.62$ & $12.71\pm 0.61$ & $12.36\pm 0.54$ & $11.90\pm 0.50$ & $\mbox{\bfseries\fontsize{8.65}{9.75}\selectfont 11.66}\pm 0.46$ \\
 &  & All & $44.04$ & $45.23$ & $42.36$ & $40.63$ & $40.40$ & $40.11$ & $\mbox{\bfseries\fontsize{8.65}{9.75}\selectfont 39.93}$ \\
\addlinespace[2.8pt]
 & 0.01 & Weak & $19.10\pm 0.49$ & $21.49\pm 0.64$ & $20.28\pm 0.72$ & $17.88\pm 0.71$ & $17.04\pm 0.65$ & $16.20\pm 0.60$ & $\mbox{\bfseries\fontsize{8.65}{9.75}\selectfont 15.64}\pm 0.53$ \\
 &  & All & $46.03$ & $47.61$ & $46.86$ & $45.05$ & $44.49$ & $43.88$ & $\mbox{\bfseries\fontsize{8.65}{9.75}\selectfont 43.56}$ \\
\midrule
HellaSwag & 0.05 & Weak & $13.06\pm 0.31$ & $13.20\pm 0.44$ & $10.17\pm 0.43$ & $9.92\pm 0.45$ & $9.68\pm 0.41$ & $\mbox{\bfseries\fontsize{8.65}{9.75}\selectfont 9.09}\pm 0.37$ & $9.13\pm 0.37$ \\
 &  & All & $41.95$ & $41.91$ & $39.87$ & $38.85$ & $38.65$ & $\mbox{\bfseries\fontsize{8.65}{9.75}\selectfont 38.17}$ & $38.19$ \\
\addlinespace[2.8pt]
 & 0.01 & Weak & $15.33\pm 0.37$ & $16.08\pm 0.41$ & $13.66\pm 0.44$ & $13.27\pm 0.46$ & $12.76\pm 0.42$ & $11.96\pm 0.36$ & $\mbox{\bfseries\fontsize{8.65}{9.75}\selectfont 11.55}\pm 0.33$ \\
 &  & All & $43.52$ & $43.90$ & $42.31$ & $41.80$ & $41.46$ & $40.94$ & $\mbox{\bfseries\fontsize{8.65}{9.75}\selectfont 40.66}$ \\
\bottomrule
\end{tabular*}
\end{minipage}\par\smallskip

On \textsf{HellaSwag} at $\alpha=0.05$, the mean query fraction for weak models is $9.09\%$ for \textsc{Mix} and $9.13\%$ for \textsc{Refresh}. At $\alpha=0.01$, the respective fractions are $11.96\%$ and $11.55\%$.

\par\endgroup\clearpage
\begingroup\fontsize{9.5}{10.8}\selectfont
\setlength{\parskip}{1.7pt}\setlength{\abovedisplayskip}{4pt}\setlength{\belowdisplayskip}{4pt}
\setlength{\abovedisplayshortskip}{2pt}\setlength{\belowdisplayshortskip}{3pt}
\subsection{Query Cost and Errors by Benchmark}\label{app:perbenchmark}
Table~\ref{tab:tasks} groups the 464 score tables in Table~\ref{tab:archive} into 20 combinations of archive, grouping scheme, and benchmark. Each row averages over groups and permutations on one benchmark, covering $16\times32=512$ runs in archive A or $32\times32=1{,}024$ in archive B. Each benchmark has equal weight within its setting.

\par\smallskip\noindent\begin{minipage}{\linewidth}\centering

\captionof{table}{Mean query fractions and errors by benchmark. The top panel gives each baseline mean minus the \textsc{Refresh} mean in percentage points (pp) and counts \textsc{Refresh} errors in the last column. We use unrounded means for differences and row minima (bold). On \textsf{GPQA} in \textsf{A-R}, \textsc{OneRefresh} has a slightly lower unrounded mean than \textsc{Refresh}. The bottom panel counts errors for all nine methods in Table~\ref{tab:archive}.}\label{tab:tasks}

\newcommand{\LowestCost}[1]{{\bfseries\selectfont #1}}\fontsize{8.65}{9.45}\selectfont\setlength{\tabcolsep}{1.8pt}\renewcommand{\arraystretch}{1.00}

\begin{tabular*}{\linewidth}{@{\extracolsep{\fill}}llrrrrrrrr@{}}
\toprule
&&\multicolumn{5}{c}{Mean query fraction (\%)}&\multicolumn{2}{c}{\textsc{Refresh} savings (pp)}&\\
\cmidrule(lr){3-7}\cmidrule(lr){8-9}
Group & Benchmark & \textsc{Alpha} leader & \textsc{PACE} (finite) & \textsc{OneRefresh} & \textsc{Mix} & \textsc{Refresh} & vs.\ \textsc{Alpha} leader & vs.\ \textsc{PACE} & Errors \\
\midrule
A-R & BBH & 9.23 & 8.71 & 7.22 & 7.25 & \LowestCost{7.20} & 2.02 & 1.50 & 2 \\
 & GPQA & 37.18 & 46.15 & \LowestCost{33.94} & 34.36 & 33.94 & 3.24 & 12.21 & 0 \\
 & IFEval & 22.61 & 21.33 & 17.73 & 17.83 & \LowestCost{17.66} & 4.95 & 3.67 & 0 \\
 & MATH & 13.41 & 12.08 & 10.18 & 10.19 & \LowestCost{10.14} & 3.27 & 1.94 & 0 \\
 & MMLU-Pro & 7.75 & 7.59 & 5.90 & 5.90 & \LowestCost{5.89} & 1.85 & 1.69 & 2 \\
 & MuSR & 46.68 & 57.20 & 41.58 & 41.85 & \LowestCost{41.39} & 5.29 & 15.82 & 2 \\
\midrule
A-N & BBH & 28.85 & 33.39 & 24.53 & 24.72 & \LowestCost{24.50} & 4.35 & 8.89 & 2 \\
 & GPQA & 73.28 & 88.75 & 70.05 & 70.29 & \LowestCost{69.93} & 3.35 & 18.83 & 3 \\
 & IFEval & 36.01 & 37.22 & 29.34 & 29.43 & \LowestCost{29.14} & 6.87 & 8.08 & 0 \\
 & MATH & 26.40 & 22.07 & 17.51 & 17.56 & \LowestCost{17.43} & 8.97 & 4.65 & 0 \\
 & MuSR & 56.71 & 70.68 & 51.40 & 51.65 & \LowestCost{51.36} & 5.35 & 19.32 & 1 \\
\midrule
B-R & ARC & 37.55 & 33.95 & 28.00 & 28.08 & \LowestCost{27.78} & 9.77 & 6.18 & 0 \\
 & GSM8K & 13.00 & 12.38 & 10.30 & 10.34 & \LowestCost{10.29} & 2.71 & 2.09 & 5 \\
 & HellaSwag & 23.58 & 15.12 & 12.00 & 12.02 & \LowestCost{11.96} & 11.62 & 3.16 & 1 \\
 & MMLU & 11.50 & 10.90 & 8.80 & 8.80 & \LowestCost{8.78} & 2.72 & 2.12 & 2 \\
 & WinoGrande & 45.66 & 45.82 & 35.53 & 35.72 & \LowestCost{35.32} & 10.34 & 10.50 & 0 \\
\midrule
B-N & ARC & 65.00 & 69.09 & 51.93 & 52.28 & \LowestCost{51.63} & 13.37 & 17.45 & 3 \\
 & GSM8K & 25.82 & 25.40 & 19.99 & 20.05 & \LowestCost{19.91} & 5.91 & 5.49 & 0 \\
 & HellaSwag & 47.74 & 36.69 & 27.99 & 27.91 & \LowestCost{27.66} & 20.08 & 9.03 & 1 \\
 & WinoGrande & 73.01 & 82.47 & 61.60 & 61.96 & \LowestCost{61.38} & 11.63 & 21.09 & 5 \\
\bottomrule\end{tabular*}
\par\smallskip
\small\renewcommand{\arraystretch}{0.93}
\begin{tabular*}{\linewidth}{@{\extracolsep{\fill}}lrccccccccc@{}}
\toprule
Group & Runs & \textsc{Racing-EBS} & \textsc{PPR} & \textsc{Paired} & \textsc{PACE} (finite) & \textsc{Alpha} leader & \textsc{IID-Refresh} & \textsc{OneRefresh} & \textsc{Mix} & \textsc{Refresh} \\
\midrule
A-R & 3,072 & 0 & 0 & 0 & 4 & 0 & 3 & 6 & 6 & 6 \\
A-N & 2,560 & 0 & 0 & 0 & 6 & 1 & 4 & 6 & 6 & 6 \\
B-R & 5,120 & 0 & 0 & 1 & 7 & 1 & 2 & 8 & 7 & 8 \\
B-N & 4,096 & 0 & 0 & 0 & 5 & 0 & 2 & 9 & 9 & 9 \\
\midrule
Total & 14,848 & 0 & 0 & 1 & 22 & 2 & 11 & 29 & 28 & 29 \\
\bottomrule\end{tabular*}

\end{minipage}\par\smallskip

\textsc{Refresh} has a lower mean query fraction than finite-benchmark \textsc{PACE} in all 20 combinations. Savings range from 1.50 to 21.09 percentage points and peak on \textsf{WinoGrande} in \textsf{B-N}. The largest reduction relative to \textsc{Alpha} leader is 20.08 percentage points on \textsf{HellaSwag} in the same setting. \textsc{Refresh} queries less than \textsc{PACE} on 406 tables and more on 58.

\subsection{Results by Gap Between the Top Two Models}\label{app:gap}
Table~\ref{tab:gap} pools random and nearby groups by archive and gap. At a tie, selecting any leader counts as correct. Selecting a lower-scoring model counts as an error.

\par\smallskip\noindent\begin{minipage}{\linewidth}\centering

\captionof{table}{Mean query fraction and error count for \textsc{Refresh} by full-benchmark gap between the top two models.}\label{tab:gap}
\small\renewcommand{\arraystretch}{0.93}
\begin{tabular*}{\linewidth}{@{\extracolsep{\fill}}lcrrr@{}}
\toprule
Archive & Gap (percentage points) & Runs & Mean query fraction (\%) & Errors \\
\midrule
A & Tie ($0$) & 96 & 47.24 & 0 \\
A & $(0, 1]$ & 1,184 & 45.48 & 8 \\
A & $(1, 5]$ & 2,656 & 30.50 & 4 \\
A & $> 5$ & 1,696 & 10.98 & 0 \\
\midrule
B & Tie ($0$) & 192 & 53.65 & 1 \\
B & $(0, 1]$ & 4,064 & 37.03 & 10 \\
B & $(1, 5]$ & 3,552 & 25.66 & 6 \\
B & $> 5$ & 1,408 & 6.32 & 0 \\
\bottomrule
\end{tabular*}

\end{minipage}\par\smallskip

\textsc{Refresh} made 18 errors in 5,248 runs with gaps in $(0,1]$ percentage points and none in 3,104 runs with gaps above 5 points. Of the other 11 errors, 10 arose at gaps in $(1,5]$ points and 1 at a tie in archive~B.
\par\endgroup\clearpage

\subsection{Additional Baselines, Model Counts, and Error Probability Bounds}\label{app:additional}
The first three rows of Table~\ref{tab:extra} vary the number of models or the error probability bound for \textsc{Mix}, using 8 permutations per table. The other rows reuse the groups and 32 permutations in Table~\ref{tab:archive}. Comparing \textsc{Split} here with the default \textsc{Mix} in Table~\ref{tab:archive} isolates the effect of splitting the error budget across models on query cost.

\par\medskip\noindent\begin{minipage}{\linewidth}\centering

\captionof{table}{Mean query fractions (\%, mean $\pm$ cluster standard error) and total errors. The first three rows use 8 permutations. All remaining rows use $K=12$, $\alpha=0.05$, and 32 permutations. Table~\ref{tab:archive} reports the default \textsc{Mix} and \textsc{Refresh} results.}\label{tab:extra}

\small\setlength{\tabcolsep}{3pt}\renewcommand{\arraystretch}{1.13}

\resizebox{1\linewidth}{!}{%
\begin{tabular}{@{}lccccc@{}}
\toprule
Method & \textsf{A-R} & \textsf{A-N} & \textsf{B-R} & \textsf{B-N} & Errors / runs \\
\midrule
\textsc{Mix} ($K=4, \alpha=0.05$, 8 perms.) & $25.78 \pm 1.21$ & $49.32 \pm 1.76$ & $24.92 \pm 1.25$ & $48.61 \pm 1.38$ & 26 / 11,136 \\
\textsc{Mix} ($K=24, \alpha=0.05$, 8 perms.) & $16.62 \pm 1.21$ & $31.50 \pm 2.35$ & $16.71 \pm 0.68$ & $35.18 \pm 1.59$ & 2 / 1,856 \\
\textsc{Mix} ($K=12, \alpha=0.01$, 8 perms.) & $22.61 \pm 1.02$ & $43.61 \pm 2.30$ & $21.90 \pm 0.86$ & $45.45 \pm 1.42$ & 2 / 3,712 \\
\midrule
\textsc{Leader} (leader accounts only) & $19.63 \pm 0.93$ & $38.91 \pm 2.17$ & $19.12 \pm 0.83$ & $40.83 \pm 1.40$ & 33 / 14,848 \\
\textsc{Variance} leader & $23.82 \pm 1.13$ & $45.94 \pm 2.32$ & $22.76 \pm 0.99$ & $48.08 \pm 1.51$ & 43 / 14,848 \\
\textsc{Max} (pairwise each round, $(K-1)/\alpha$) & $21.26 \pm 0.95$ & $40.98 \pm 2.13$ & $20.64 \pm 0.82$ & $42.54 \pm 1.34$ & 10 / 14,848 \\
\textsc{Pool} (equal rival weights) & $20.93 \pm 0.93$ & $40.33 \pm 2.08$ & $20.33 \pm 0.81$ & $41.84 \pm 1.31$ & 10 / 14,848 \\
\textsc{Kelly} leader & $19.71 \pm 0.98$ & $39.74 \pm 2.28$ & $19.10 \pm 0.88$ & $41.70 \pm 1.48$ & 65 / 14,848 \\
\textsc{IID-Mix} (no finite-population correction) & $26.52 \pm 1.26$ & $51.70 \pm 2.72$ & $24.92 \pm 1.13$ & $54.99 \pm 1.65$ & 11 / 14,848 \\
\textsc{Split} (\textsc{Mix} with $\alpha/K$) & $24.15 \pm 1.03$ & $45.54 \pm 2.26$ & $23.31 \pm 0.90$ & $47.42 \pm 1.41$ & 1 / 14,848 \\
\textsc{Static} (one rival, one fit) & $19.56 \pm 0.93$ & $38.72 \pm 2.16$ & $19.02 \pm 0.82$ & $40.60 \pm 1.38$ & 28 / 14,848 \\
\bottomrule
\end{tabular}
}

\end{minipage}\par\medskip

\subsection{Nonbinary Scores and the Finite Population Correction}\label{app:nonbinary}
Table~\ref{tab:tqa_iid} reports query costs and errors separately for \textsf{TruthfulQA}, which has nonbinary scores. We form nearby groups using \textsf{MMLU} scores. Each grouping scheme uses 32 groups with 32 permutations per group.

\par\medskip\noindent\begin{minipage}{\linewidth}\centering

\captionof{table}{Results on \textsf{TruthfulQA} with $N=817$, $K=12$, and $\alpha=0.05$. Query fractions are means $\pm$ cluster standard errors.}\label{tab:tqa_iid}

\small\renewcommand{\arraystretch}{1.06}

\begin{tabular*}{\linewidth}{@{\extracolsep{\fill}}lccr@{}}
\toprule Method & Random (\%) & Nearby (\%) & Errors / 2,048 \\ \midrule
\textsc{Racing-EBS} & $87.57 \pm 1.37$ & $97.44 \pm 0.72$ & 0 \\
\textsc{Alpha} leader & $27.87 \pm 1.87$ & $47.10 \pm 3.01$ & 0 \\
\textsc{IID-Mix} (i.i.d.) & $22.13 \pm 2.12$ & $42.01 \pm 3.55$ & 0 \\
\textsc{IID-Refresh} (i.i.d.) & $21.87 \pm 2.08$ & $41.06 \pm 3.44$ & 0 \\
\textsc{Split} ($\alpha/K$) & $22.31 \pm 1.79$ & $38.48 \pm 2.93$ & 0 \\
\textsc{Leader} & $18.03 \pm 1.68$ & $32.45 \pm 2.86$ & 2 \\
\textsc{Mix} (one fit) & $18.04 \pm 1.66$ & $32.24 \pm 2.82$ & 1 \\
\textbf{\textsc{Refresh} (ours)} & $\mathbf{17.87 \pm 1.63}$ & $\mathbf{31.73 \pm 2.75}$ & 1 \\
\bottomrule\end{tabular*}

\end{minipage}\par\medskip

\paragraph{Finite-population correction.}
In nearby groups on all nine binary benchmarks, \textsc{Mix} has a lower mean query fraction than \textsc{IID-Mix}, which omits the finite-population correction. The reduction ranges from $5.63$ to $22.22$ percentage points. The largest drop occurs on \textsf{WinoGrande} in archive B, from $84.18\%$ to $61.96\%$.
\clearpage
\section{Fixed Budgets and Robustness}
\label{app:robust}
\subsection{Model Selection Under a Fixed Budget}
\label{app:hardbudget}
In Section~\ref{sec:exp}.2, the mean query fraction for \textsc{Refresh} is close to $40\%$ in both nearby settings. How does a cap on queries per run affect the error rate? We set a per-run budget of $B=\lfloor\beta NK\rfloor$ with $\beta\in\{0.1,0.2,0.4\}$. \textsc{Capped Mix} runs \textsc{Mix} at $\alpha=0.05$. When the remaining budget cannot cover another question for all active models, it selects the active model with the highest cumulative score. The guarantee in~\eqref{eq:validity} then ceases to apply.

\par\noindent\begin{minipage}{\linewidth}
\centering
\includegraphics[width=\linewidth]{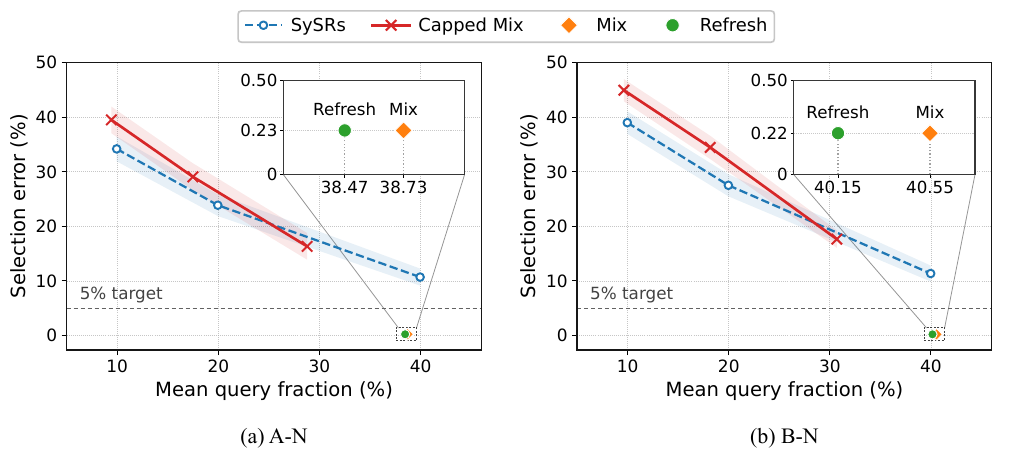}
\captionof{figure}{Actual mean query fractions and error rates in the two nearby settings. From left to right, points on each line correspond to per-run caps of $10\%$, $20\%$, and $40\%$. Shading spans one standard error on either side of the mean error rate, clustered by model group. The dashed horizontal line marks the $5\%$ error target. The insets magnify the results for uncapped \textsc{Mix} and \textsc{Refresh}.}
\label{fig:regimes}
\end{minipage}\par

At a $40\%$ cap (Figure~\ref{fig:regimes}), \textsc{SySRs} queries $39.95\%$--$39.97\%$ of the table on average. The mean query fractions for \textsc{Capped Mix} are $28.78\%\pm1.19\%$ in \textsf{A-N} and $30.69\%\pm0.73\%$ in \textsf{B-N}. Both methods have error rates above $10\%$ in both nearby settings. Without a cap, \textsc{Mix} and \textsc{Refresh} query $38.47\%$--$40.55\%$ of the table on average. Both have error rates of $0.23\%$ in \textsf{A-N} and $0.22\%$ in \textsf{B-N}. \textsc{Refresh} uses slightly fewer queries on average in both settings. Table~\ref{tab:hardcap} summarizes the fixed-budget results for all 464 score tables.\par

For example, at a $40\%$ cap in \textsf{A-N}, \textsc{Capped Mix} queries $28.78\%$ of the table on average with a $16.33\%$ error rate. \textsc{SySRs} queries $39.95\%$ with a $10.70\%$ error rate. In this setting, truncating \textsc{Mix} saves queries at the cost of more errors.

In random groups, raising the cap from $10\%$ to $40\%$ reduces the \textsc{SySRs} error rate from $16.73\%$ to $3.22\%$ in archive A and from $18.65\%$ to $3.22\%$ in archive B. The corresponding rates for \textsc{Capped Mix} fall from $19.43\%$ to $3.32\%$ and from $21.17\%$ to $1.93\%$, respectively.

\clearpage
\par\medskip\noindent\begin{minipage}{\linewidth}\centering

\captionof{table}{Actual mean query fractions (Cost) and error rates (Error) under fixed budgets, both as percentages. Error rates are means $\pm$ standard errors clustered by model group. Bold marks the lowest error rate for each budget and setting. Column headings give run counts in parentheses. Each method uses 14,848 runs per budget, with 32 permutations per table.}\label{tab:hardcap}
\fontsize{8.8}{10.3}\selectfont
\setlength{\tabcolsep}{1.6pt}\renewcommand{\arraystretch}{1.10}
\medmuskip=2mu
\begin{tabular*}{\linewidth}{@{\extracolsep{\fill}}llrcrcrcrc@{}}
\toprule
 & & \multicolumn{4}{c}{Random groups (\%)} & \multicolumn{4}{c}{Nearby groups (\%)} \\
\cmidrule(lr){3-6}\cmidrule(l){7-10}
 & & \multicolumn{2}{c}{\textsf{A-R} (3,072)} & \multicolumn{2}{c}{\textsf{B-R} (5,120)} & \multicolumn{2}{c}{\textsf{A-N} (2,560)} & \multicolumn{2}{c}{\textsf{B-N} (4,096)} \\
\cmidrule(lr){3-4}\cmidrule(lr){5-6}\cmidrule(lr){7-8}\cmidrule(l){9-10}
Cap & Method & Cost & Error & Cost & Error & Cost & Error & Cost & Error \\
\midrule
10\% & \textsc{Uniform} & 9.98 & $24.48 \pm 1.90$ & 9.97 & $26.23 \pm 1.75$ & 9.97 & $41.17 \pm 2.55$ & 9.96 & $47.68 \pm 1.97$ \\
 & \textsc{SR} & 9.95 & $20.77 \pm 1.82$ & 9.97 & $27.52 \pm 1.96$ & 9.95 & $40.16 \pm 2.47$ & 9.96 & $52.73 \pm 1.75$ \\
 & \textsc{UCB-E} & 10.00 & $19.27 \pm 1.86$ & 10.00 & $25.59 \pm 1.67$ & 10.00 & $39.34 \pm 2.27$ & 10.00 & $51.68 \pm 1.83$ \\
 & \textsc{SySRs} & 9.95 & $\mbox{\bfseries\fontsize{8.65}{9.75}\selectfont 16.73} \pm 1.51$ & 9.97 & $\mbox{\bfseries\fontsize{8.65}{9.75}\selectfont 18.65} \pm 1.63$ & 9.95 & $\mbox{\bfseries\fontsize{8.65}{9.75}\selectfont 34.18} \pm 2.28$ & 9.96 & $\mbox{\bfseries\fontsize{8.65}{9.75}\selectfont 38.99} \pm 2.06$ \\
 & \textsc{Capped Mix} & 7.77 & $19.43 \pm 1.58$ & 8.01 & $21.17 \pm 1.62$ & 9.42 & $39.49 \pm 2.44$ & 9.63 & $44.92 \pm 2.04$ \\
\midrule
20\% & \textsc{Uniform} & 19.97 & $16.73 \pm 1.68$ & 19.97 & $19.16 \pm 1.76$ & 19.97 & $32.46 \pm 2.52$ & 19.97 & $37.92 \pm 1.90$ \\
 & \textsc{SR} & 19.95 & $13.18 \pm 1.52$ & 19.97 & $18.79 \pm 1.77$ & 19.95 & $29.96 \pm 2.17$ & 19.96 & $43.09 \pm 2.08$ \\
 & \textsc{UCB-E} & 20.00 & $\mbox{\bfseries\fontsize{8.65}{9.75}\selectfont 8.33} \pm 1.43$ & 20.00 & $11.78 \pm 1.21$ & 20.00 & $25.35 \pm 1.81$ & 20.00 & $37.60 \pm 1.90$ \\
 & \textsc{SySRs} & 19.95 & $9.80 \pm 1.51$ & 19.97 & $11.43 \pm 1.38$ & 19.95 & $\mbox{\bfseries\fontsize{8.65}{9.75}\selectfont 23.87} \pm 1.98$ & 19.96 & $\mbox{\bfseries\fontsize{8.65}{9.75}\selectfont 27.51} \pm 2.02$ \\
 & \textsc{Capped Mix} & 12.94 & $10.51 \pm 1.43$ & 13.46 & $\mbox{\bfseries\fontsize{8.65}{9.75}\selectfont 10.45} \pm 1.22$ & 17.49 & $29.06 \pm 2.48$ & 18.17 & $34.45 \pm 2.14$ \\
\midrule
40\% & \textsc{Uniform} & 39.96 & $9.96 \pm 1.38$ & 39.96 & $12.09 \pm 1.37$ & 39.95 & $22.38 \pm 2.08$ & 39.95 & $27.05 \pm 2.32$ \\
 & \textsc{SR} & 39.96 & $4.56 \pm 1.11$ & 39.97 & $5.51 \pm 1.11$ & 39.95 & $14.18 \pm 1.47$ & 39.97 & $21.66 \pm 1.85$ \\
 & \textsc{UCB-E} & 40.00 & $\mbox{\bfseries\fontsize{8.65}{9.75}\selectfont 2.28} \pm 0.37$ & 40.00 & $3.85 \pm 0.47$ & 39.99 & $11.05 \pm 1.28$ & 40.00 & $15.60 \pm 1.22$ \\
 & \textsc{SySRs} & 39.96 & $3.22 \pm 1.16$ & 39.97 & $3.22 \pm 0.70$ & 39.95 & $\mbox{\bfseries\fontsize{8.65}{9.75}\selectfont 10.70} \pm 1.56$ & 39.97 & $\mbox{\bfseries\fontsize{8.65}{9.75}\selectfont 11.35} \pm 1.46$ \\
 & \textsc{Capped Mix} & 17.86 & $3.32 \pm 1.02$ & 18.36 & $\mbox{\bfseries\fontsize{8.65}{9.75}\selectfont 1.93} \pm 0.59$ & 28.78 & $16.33 \pm 2.44$ & 30.69 & $17.65 \pm 1.60$ \\
\bottomrule
\end{tabular*}

\end{minipage}\par\medskip

\paragraph{Uniform evaluation and successive rejects.}
\textsc{Uniform} queries every model on the first $\lfloor B/K\rfloor$ questions in a shared order. When $j$ models remain, \textsc{SR} \citep{audibert2010} and \textsc{SySRs} \citep{lyu2026} bring each model's cumulative question count to $b_j=\min\{N,\lceil z/j\rceil\}$ and eliminate the model with the lowest cumulative score. We set
\[
 z=\frac{B-K}{1/2+\sum_{j=2}^K 1/j}.
\]
If $z>2N$, we increase $z$ by binary search to use as much of the budget as possible subject to $b_2+\sum_{j=2}^K b_j\le B$. \textsc{SySRs} uses a shared question order. \textsc{SR} samples questions independently without replacement for each model.

\paragraph{Selection by upper confidence bound.}
In the main fixed-budget experiment, \textsc{UCB-E} samples questions independently without replacement for each model. It first queries each model once. Among models with unanswered questions, it then maximizes the current mean plus $1/\sqrt{t_i}$, where $t_i$ counts the questions model $i$ has answered. The final choice maximizes the mean over answered questions.

\clearpage
\subsection{Parameter Sensitivity of the Single-Fit Variant}
\label{app:settings}
By default, \textsc{Mix} allocates $0.10$ of its initial capital to the joint comparison account and uses a ridge penalty of 8. The pilot coefficient $a$ sets the first fitting round $m=\lceil aN/\sqrt{1+\ell}\rceil$, with default $a=0.10$. We vary one parameter at a time. All 12 configurations, including the default, use $K=12$ and $\alpha=0.05$, for a total of 178,176 runs.

\par\medskip\noindent\begin{minipage}{\linewidth}\centering

\captionof{table}{Parameter sensitivity of \textsc{Mix}. The maximum change is the largest absolute difference in mean query fraction from the corresponding default across the four settings and the listed parameter values. The error range spans the total error counts for the configurations in each row. All configurations share 32 permutations per score table, for 14,848 runs per configuration.}\label{tab:sens}
\small\setlength{\tabcolsep}{2pt}\renewcommand{\arraystretch}{1.2}
\begin{tabular*}{\linewidth}{@{\extracolsep{\fill}}lccc@{}}
\toprule
Parameter & Nondefault values & Max.\ change (percentage points) & Error counts \\
\midrule
Initial share of joint account & $0,\,0.05,\,0.20,\,0.30$ & 0.280 & 21--33 \\
Ridge penalty & $2,\,4,\,16,\,32$ & 0.244 & 27--28 \\
Pilot coefficient $a$ & $0.05,\,0.15,\,0.20$ & 0.100 & 26--29 \\
\bottomrule
\end{tabular*}

\end{minipage}\par\medskip

The largest change from the \textsc{Mix} default in Table~\ref{tab:sens} occurs in \textsf{B-N}. Reducing the initial share of the joint comparison account from $0.10$ to $0$ raises the mean query fraction from $40.55\%$ to $40.83\%$, an increase of about $0.28$ percentage points. This leaves only the leader accounts, giving exactly \textsc{Leader}.
\subsection{Computational Cost of Scheduling Evaluations}\label{app:runtime}
We time the evaluation scheduler on stored score tables. For each benchmark, we use 16 random groups of 12 models, 8 permutations per group, and $\alpha=0.05$. After warm-up, we average the time spent updating accounts, fitting weights, and eliminating models over 128 single-threaded runs (Table~\ref{tab:time}). Timings exclude question permutation and model inference.

\par\medskip\noindent\begin{minipage}{\linewidth}\centering

\captionof{table}{Mean single-threaded CPU time (ms per run) over 128 runs per method on each benchmark.}\label{tab:time}

\small\renewcommand{\arraystretch}{1.13}

\begin{tabular*}{\linewidth}{@{\extracolsep{\fill}}lrrrr@{}}
\toprule Benchmark & Questions & \textsc{Leader} & \textsc{Mix} & \textsc{Refresh} \\ \midrule
GPQA & 1,192 & 0.117 & 0.186 & 0.245 \\
MMLU-Pro & 12,032 & 0.316 & 0.342 & 0.346 \\
GSM8K & 1,319 & 0.066 & 0.072 & 0.080 \\
MMLU & 14,042 & 0.577 & 0.628 & 0.684 \\
\bottomrule\end{tabular*}

\end{minipage}\par\medskip

Across the four benchmarks, \textsc{Refresh} takes $0.080$--$0.684$ ms per run on average, adding about $0.004$--$0.059$ ms per run over \textsc{Mix}, which fits only once.

\paragraph{Numerical stability.}
We stop fitting when the largest coordinate change in a sweep falls below $10^{-10}/N$. We multiply account thresholds by $1+10^{-12}$ to reduce spurious crossings due to rounding. We rechecked all 14,848 main-experiment runs with double-double arithmetic and an independent implementation of balance rescaling. Some fits took different numbers of iterations, but for both \textsc{Refresh} and \textsc{Mix}, model exit rounds, total query counts, and final selections agreed at both precisions in every run.

\end{document}